\documentclass[10pt,twocolumn,letterpaper]{article}

\usepackage{xcolor}

\renewcommand{\paragraph}[1]{\vspace{.1em}\noindent\textbf{#1}}
\usepackage[pagenumbers]{cvpr} 

\usepackage{multirow}
\usepackage{makecell}
\usepackage{array}
\usepackage{bm}
\usepackage{tikz}
\usepackage{colortbl}
\usetikzlibrary{positioning,arrows.meta,calc}

\newcommand{\R}{\mathbb{R}}
\newcommand{\Loss}{\mathcal{L}}
\newcommand{\avg}[1]{\left\langle #1 \right\rangle}
\newcommand{\norm}[1]{\lVert #1 \rVert}
\newcommand{\Lflow}{\Loss_{\mathrm{flow}}}
\newcommand{\Lkin}{\Loss_{\mathrm{kin}}}
\newcommand{\Ldyn}{\Loss_{\mathrm{dyn}}}
\newcommand{\Ltraj}{\Loss_{\mathrm{traj}}}
\newcommand{\Lrig}{\Loss_{\mathrm{rig}}}
\newcommand{\LE}{\Loss_{E}}
\newcommand{\LP}{\Loss_{P}}
\newcommand{\Energy}{\mathcal{E}}

\newcommand{\zTwoD}{z_{\mathrm{2D}}}
\newcommand{\zThreeD}{z_{\mathrm{3D}}}
\newcommand{\up}{$\uparrow$}
\newcommand{\down}{$\downarrow$}

\newcommand{\na}{--}

\definecolor{stagegray}{rgb}{0.929,0.933,0.941}
\definecolor{stageblue}{rgb}{0.851,0.910,0.973}
\definecolor{stagegreen}{rgb}{0.847,0.933,0.863}
\definecolor{stageorange}{rgb}{0.992,0.894,0.800}

\newcommand{\docappendixnumbering}{%
  \setcounter{table}{0}%
  \setcounter{figure}{0}%
  \counterwithin{table}{section}%
  \renewcommand{\thetable}{\thesection\arabic{table}}%
  \renewcommand{\thefigure}{A\arabic{figure}}%
}

\usepackage{lineno}

\definecolor{cvprblue}{rgb}{0.21,0.49,0.74}
\usepackage[pagebackref,breaklinks,colorlinks,allcolors=cvprblue]{hyperref}

\def\confName{CVPR}
\def\confYear{2027}

\title{PhySpark: Physics-Aligned Post-Training for Video World Models}

\author{Deming Li$^{1,2\dagger}$ \quad Shuang Wu$^{2}$ \quad Yuke Zhu$^{2,3}$ \quad Yilun Du$^{2,4}$ \quad Hongyuan Yuan$^{2\ddagger}$\\[3pt]
{\normalsize $^{1}$Johns Hopkins University \qquad $^{2}$NVIDIA}\\[2pt]
{\normalsize $^{3}$The University of Texas at Austin \qquad $^{4}$Harvard University}\\[4pt]
{\normalsize \href{https://physpark-nv.github.io/}{\nolinkurl{physpark-nv.github.io}}}}

\hypersetup{pdftitle={PhySpark: Physics-Aligned Post-Training for Video World Models},pdfauthor={Deming Li, Shuang Wu, Yuke Zhu, Yilun Du, Hongyuan Yuan}}

\begin{document}

\twocolumn[{%
\renewcommand\twocolumn[1][]{#1}%
\maketitle
\begin{center}
  \vspace{-1.5em}
  \includegraphics[width=\textwidth]{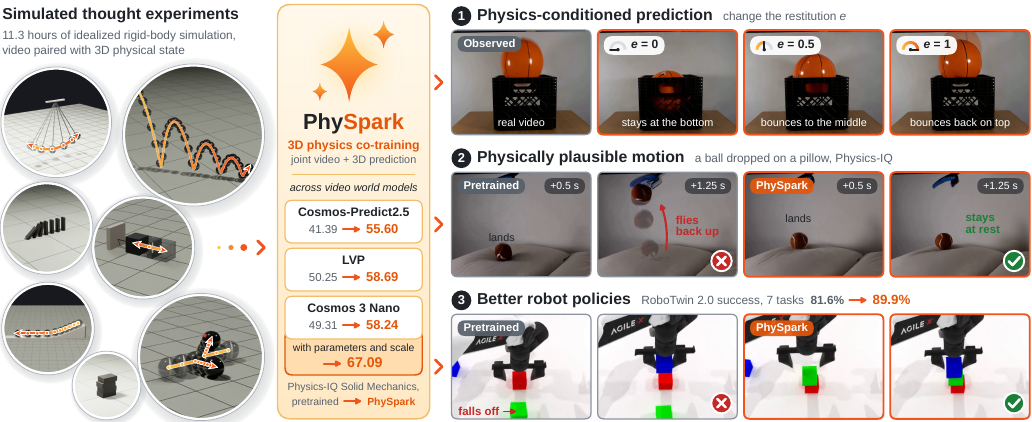}
  \captionof{figure}{\textbf{We present PhySpark, a post-training framework that improves the physical understanding of video world models.}
Inspired by physicists’ thought experiments, our training data depict simple, idealized events that highlight fundamental physical principles. During post-training, PhySpark jointly predicts video and 3D motion through a shared transformer with kinematic and dynamic constraints on the 3D outputs. PhySpark enables 1. physical prediction with physical parameters conditioning, 2. improves Physics-IQ Solid Mechanics scores across three video backbones, and 3. transfers to robot learning with higher RoboTwin 2.0 policy success.}
  \label{fig:teaser}
\end{center}
\vspace{1em}
}]

{\renewcommand{\thefootnote}{\fnsymbol{footnote}}%
\footnotetext[2]{Work done during an internship at NVIDIA.}%
\footnotetext[3]{Corresponding author: Hongyuan Yuan (\href{mailto:hongyuany@nvidia.com}{hongyuany@nvidia.com}).}}
  
\begin{abstract}
While modern video world models generate visually realistic videos, they often struggle to predict object motion and physical interactions accurately.
To address this limitation, we propose PhySpark, a novel post-training framework that leverages simple, idealized rigid-body simulations, analogous to physicists' thought experiments, to improve physical understanding in video world models.
PhySpark jointly predicts video and 3D motion through a shared diffusion transformer, allowing physical constraints on 3D outputs to improve the physical accuracy of generated videos. Video generation at inference requires neither explicit physical parameters nor a dedicated 3D branch; when physical parameters are available, parameter-conditioned PhySpark uses them to guide generation. Our training pipeline uses 11.29 hours of simulated physical events captured from different viewpoints. Evaluations on held-out simulated episodes demonstrate improved physical understanding across diverse scenarios, reflected in more accurate motion predictions. Across three video backbones, PhySpark achieves relative gains of up to 10.8\% over video-only fine-tuning on Physics-IQ Solid Mechanics. PhySpark-tuned Cosmos 3 Nano (16B) matches Cosmos 3 Super (64B) on this benchmark, with parameter conditioning and scale selection further increasing its relative gain to 27.1\%. On seven RoboTwin 2.0 tasks, a PhySpark-tuned policy improves mean success from 81.6\% to 89.9\% over the pretrained-model policy.
\end{abstract}

\section{Introduction}
\label{sec:intro}

Video world models trained at internet scale generate realistic videos and scene evolution~\cite{wan2025wan,brooks2024video,wiedemer2025video,kong2024hunyuanvideo,yang2025cogvideox}, making them a strong candidate for physical AI by simulating agent--environment interactions under varying input conditions~\cite{ali2025world,agarwal2026cosmos}.
Downstream applications in robot learning have been demonstrated when video world models served as visual planners~\cite{DBLP:journals/corr/abs-2512-15840,du2023learning}, learned simulators~\cite{DBLP:conf/iclr/YangDGTKSA24}, generators of synthetic demonstrations~\cite{DBLP:journals/corr/abs-2505-12705}, and backbones for visuomotor policies~\cite{DBLP:conf/icml/HuGWCWZSL025,DBLP:conf/iclr/KimGLLGLLSLFG26}.

While these applications rely on the assumption that generated videos faithfully respect scene dynamics, accurate physical reasoning remains a major hurdle for modern video world models.
Visually realistic outputs often exhibit physically implausible behaviors, such as shifts in motion trajectory, rigid-body deformation, or incorrect responses to forces, friction, and mass variations.
Physical prediction capabilities are nevertheless vital for physical AI agents operating in real-world environments.

Existing methods introduce auxiliary supervision through depth predicted jointly with RGB frames~\cite{DBLP:conf/nips/ShangZTJGWL25,DBLP:conf/iccv/ZhenSZLZDG25}, point tracks~\cite{DBLP:conf/nips/ChenCGKJRTK25}, feature alignment~\cite{DBLP:conf/cvpr/ShenXYL26,DBLP:journals/corr/abs-2606-28128}, and rewards or preferences for physically plausible generations~\cite{DBLP:journals/corr/abs-2603-23376,zhang2025mind}.
These approaches encourage geometric consistency and plausible outcomes.
However, such attributes alone fail to guarantee that the predicted movement aligns with the scene's physical parameters and underlying governing dynamics.
For example, consistent depth and point tracks can describe an isolated collision whose outgoing velocities violate momentum conservation.
The challenge is therefore to ground video representations in measurable physical states and the constraints on their evolution.

PhySpark addresses this challenge by co-training a pretrained video world model with a motion-aware 3D branch on paired simulated videos and physical states. Both branches share a diffusion transformer (DiT). Simulator trajectories and physical parameters support direct supervision of the predicted 3D dynamics, including energy and momentum constraints, with gradients updating the shared trainable parameters. The video branch does not attend to 3D features and requires no 3D input at inference. This design allows us to test whether \emph{3D physical supervision improves the physical accuracy of generated videos}, and whether \emph{the resulting representations benefit downstream robot policy learning}.

We also study parameter-conditioned PhySpark, which enables video-to-3D attention during co-training and uses physical parameters to modulate the video branch during both training and inference. This setting tests whether \emph{explicit conditioning on physical parameters further improves the physical accuracy of generated videos}.

Our contributions are as follows:
\begin{itemize}
  \item We introduce \textbf{PhySpark}, a post-training framework that transfers simulator-grounded physical supervision to video world models through joint video and 3D prediction with a shared backbone. Video generation requires neither physical parameters nor 3D inputs. A simulation dataset of diverse physics scenarios with paired videos and 3D physical states is also introduced.
  \item We demonstrate that PhySpark learns physical dynamics that generalize beyond the training parameter ranges in simulation, improves the physical accuracy of generated videos on Physics-IQ Solid Mechanics across three backbones, and enables higher end-to-end task success for PhySpark-tuned policies on RoboTwin 2.0.
  \item We also demonstrate \textbf{parameter-conditioned PhySpark}, which uses available physical parameters to guide video prediction and further improve physical accuracy.
\end{itemize}

\begin{figure*}[t]
  \centering
  \includegraphics[width=\textwidth]{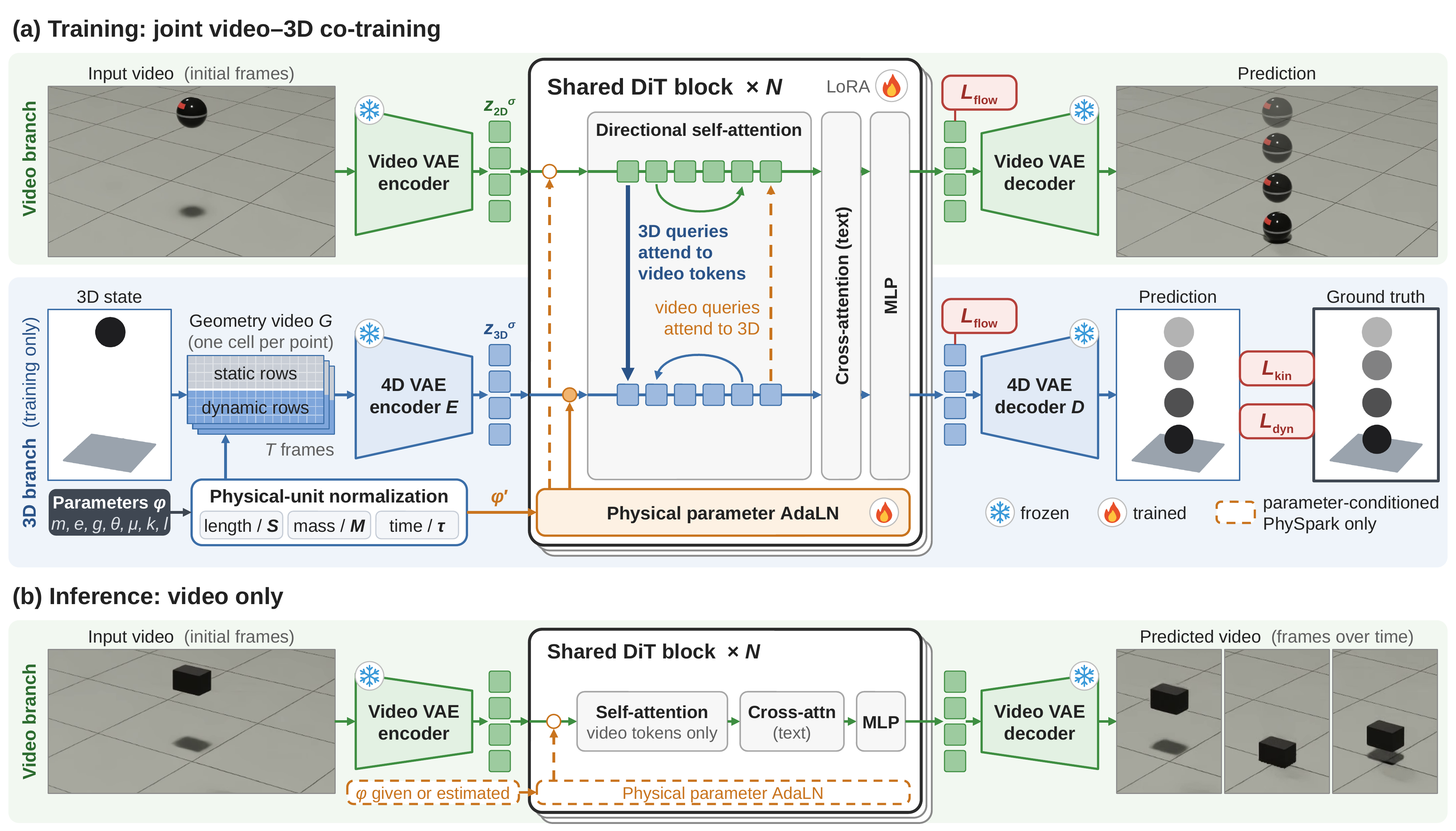}
  \caption{\textbf{PhySpark overview.}
(a)~Co-training. A simulated video and its 3D state, represented as a geometry video in physical units, are encoded by frozen VAEs and denoised jointly by one shared DiT. Self-attention is directional (Section~\ref{sec:coupling}): 3D queries attend to video tokens, while video queries attend only to video tokens, so the 3D objectives $\Lflow$, $\Lkin$, and $\Ldyn$ also update the weights that generate video. Physical parameters modulate the 3D tokens through AdaLN. The text cross-attention remains intact. (b)~Inference. The model generates video from the conditioning frames without the 3D branch. Dashed orange marks parameter-conditioned PhySpark, which adds video-to-3D attention during training and physical parameter AdaLN on the video tokens during training and inference.}
  \label{fig:arch}
\end{figure*}

\section{Related Work}
\label{sec:related}

\subsection{Physical supervision for video models}
\label{sec:related_supervision}

Recent methods use synthetic training data, auxiliary representations, and structured objectives to improve beyond visual realism.
Video fine-tuning on synthetic videos~\cite{DBLP:conf/icml/LiMPLRX25,DBLP:conf/iccv/ZhaoNWCYJW25} improves the physical fidelity of generated motion.
Other methods predict an auxiliary signal in addition to the RGB frames: depth~\cite{DBLP:conf/nips/ShangZTJGWL25,DBLP:conf/iccv/ZhenSZLZDG25}, point tracks in PointVid~\cite{DBLP:conf/nips/ChenCGKJRTK25}, or latent physical dynamics from a pretrained video representation in PHANTOM~\cite{DBLP:conf/cvpr/ShenXYL26}.
PhysisForcing~\cite{DBLP:journals/corr/abs-2606-28128} aligns intermediate DiT features with reference point trajectories and inter-region relations. PhyWorld~\cite{zhao2026phyworld} and others~\cite{DBLP:journals/corr/abs-2603-23376,zhang2025mind} optimize rewards or preferences for generations from human annotators or a vision-language model.
These approaches encourage generation plausibility based on pixel-aligned signals and preference judgments but do not tie the predicted motion to the physical parameters of the scene or test it against conservation laws, while PhySpark uses paired 3D states and ground-truth physical parameters from simulation to improve physical reasoning in video world models.

\subsection{Native dynamics and external state control}
\label{sec:related_control}

An alternative approach estimates physical states from an input image or generated frames and uses them to control video generation.
PhysGen~\cite{DBLP:conf/eccv/LiuRGW24} proposes image-space dynamics and renders the simulated motion with a video diffusion model.
PhysCtrl~\cite{DBLP:conf/nips/WangCHDLGL25} leverages 3D point trajectories and object properties to drive a pretrained image-to-video model.
PhyCo~\cite{DBLP:conf/cvpr/NarayananJNC26} trains a ControlNet on simulated videos that conditions a frozen video diffusion model on a spatial property map and VLM supervision.
PSIVG~\cite{DBLP:conf/cvpr/FooHLMBT26} reconstructs a 4D scene from a template video and iteratively optimizes with a physics simulator to guide the generation and Yuan \etal~\cite{DBLP:conf/cvpr/YuanZFBHHHBDR26} steer sampling at inference with a latent world model as the reward.
However, these methods keep the physics outside the generator, and leverage a simulator, reconstructed trajectory model, control map, or test-time search at inference time with additional cost, whereas PhySpark trains physical knowledge into weights of video world model and enables physics-aware generation without an additional 3D branch.

\section{PhySpark}
\label{sec:method}

A video generation objective rewards plausible appearance but constrains the underlying physical state only implicitly, whereas physical laws are defined in the 3D physical state.
To enable kinematic and dynamic constraints via the complete physical state, PhySpark post-trains a pretrained video world model by co-optimizing it to predict the corresponding 3D event dynamics within a simulated environment.

\subsection{3D representation and 4D VAE}
\label{sec:repr}

\paragraph{Point state.}
A physical event is represented by the trajectories of $N$ points sampled on the static support, dynamic objects, and connectors in the scene, with correspondence fixed over its $T$ frames.
For point $i$ on object $j$, the state at each frame is
\begin{equation}
  x_i = [p_i, \bar{v}_j, u_i, \phi_i] \in \R^{16}, \quad u_i = \omega_j \times (p_i - \bar{p}_j),
  \label{eq:state}
\end{equation}
where $p_i \in \R^{3}$ is the position, $\bar{p}_j, \bar{v}_j \in \R^{3}$ are the centroid and centroid velocity of the object's sampled points, $\omega_j \in \R^{3}$ is its angular velocity, and $\phi_i \in \R^{7}$ holds the physical parameters; stacking all points gives the state $X_t \in \R^{N\times C}$ with $C$ channels per point.
The translational velocity $\bar{v}_j$ and the rotation velocity $u_i$ in tangential directions sum to the point velocity.
The split mirrors rigid-body kinematics: $\bar{v}_j$ is shared by all points of an object and $u_i$ is linear in the offset from its centroid.
Motion alone does not determine a physical event, as the same initial state evolves differently under a different mass, restitution, or friction.
We therefore add the physical parameters $\phi_i$ to the state at two levels.
Per-object parameters are the mass $m_j$ and restitution $e_j$ of object $j$; global parameters are the gravitational acceleration $g$, incline angle $\theta$, and dynamic friction $\mu_d$ of the scene, and the stiffness $k$ and length $L$ of the spring connector.
Each parameter in $\phi_i$ acts on the points it applies to and otherwise takes a placeholder value.

\paragraph{Geometry video and 4D VAE.}
To denoise the 3D state with the video backbone and align it with the video in time, we store the sequence of states $X \in \R^{T\times N\times C}$ as a \emph{geometry video} $G \in \R^{T\times H\times W\times C}$, whose 2D grid holds spatial coordinates~\cite{briceno2003geometry}. Specifically, we assign $N = H\times W$ points with each point $i$ to cell $\pi(i)$ of an $H \times W$ grid by a bijection $\pi$, computed once per episode on its first frame and fixed over time. Since the VAE and the DiT process local patches of this grid, we propose an object-aware Hilbert layout that keeps neighboring points in neighboring cells: each object has its own rows, within which its points are ordered along a 3D Hilbert curve and placed along a 2D space-filling curve, similar to serialization of point clouds for transformers~\cite{wu2024ptv3}. We repurpose a causal video VAE~\cite{wan2025wan} into a 4D geometry VAE to encode $\zThreeD=E(G)$ and reconstruct $\hat{G}=D(\zThreeD)$. Training objectives use kinematic loss, as detailed in Section~\ref{sec:objectives}. During co-training the VAE is frozen to separate reconstruction error from diffusion prediction error.

\paragraph{Physical unit normalization.}
Physical events span substantially different scales: free fall may cover several meters, whereas spring oscillations span centimeters.
In raw SI units, small motions occupy a narrow numerical range, while larger-valued events can dominate reconstruction losses and their gradients.
We introduce \emph{physical unit normalization} to bring motion states and physical parameters into suitable numerical ranges while preserving their physical relationships. For example, length scaling acts like choosing an appropriate magnification: large motions are viewed from farther away, and small motions through a magnifying glass. Conventional per-channel normalization breaks the relation between position and velocity. Physical unit normalization converts every dimensional quantity consistently using one isotropic length unit $S$, a time unit $\tau$, and a mass unit $M$.
We fix $\tau$ while $S$ is set to half the scene extent, \ie length of static floor, and $M$ to the mass of its heaviest valid object:
\begin{equation}
  S = \tfrac{1}{2}\norm{p_{\max} - p_{\min}}_{\infty}, \quad M = \max(m_j),
  \label{eq:units_scale}
\end{equation}
where $p_{\max}$ and $p_{\min}$ are the maximum and minimum of point positions, and $m_j$ is the mass of object $j$. The normalized physical quantities are
\begin{equation}
  \begin{gathered}
  p' = (p - c)/S, \quad [\bar{v}', u'] = [\bar{v}, u]\,\tau/S, \quad L' = L/S, \\
  m' = m/M, \quad k' = k\tau^{2}/M, \quad g' = g\tau^{2}/S,
  \end{gathered}
  \label{eq:units}
\end{equation}
where $c$ is the scene center. Dimensionless restitution, friction, and angles remain unchanged.
With $t' = t/\tau$, these conversions preserve $\mathrm{d}p'/\mathrm{d}t' = \bar{v}' + u'$. Energy and momentum are measured in the same units with scalings of $MS^{2}/\tau^{2}$ and $MS/\tau$, so that the dynamic loss of Section~\ref{sec:objectives} is consistently normalized as the input.

\subsection{Coupling the video and 3D branches in DiT}
\label{sec:coupling}

We jointly denoise video and 3D latents as a unified token sequence with a shared DiT to transfer physical knowledge to video generation. Directional attention allows 3D queries to access video features without the reverse direction, enabling video-only inference without simulator states or physical parameters. When physical parameters are available, parameter-conditioned PhySpark uses them to guide prediction.

\paragraph{Joint denoising.}
Let $\zTwoD \in \R^{T'\times h\times w\times d}$ be the video latent and $\zThreeD$ the 3D latent of Section~\ref{sec:repr}, which has the same $T'$ latent frames.
Each branch uses its own patch embedding and output head; initialization details are given in the supplement. All other weights inside the DiT blocks are shared. We hypothesize that \emph{physical supervision in the 3D branch can implicitly affect video generation in the video branch}.
The 3D and video tokens have the same temporal indices and disjoint spatial indices. Each latent $z \in \{\zTwoD, \zThreeD\}$ is noised along the rectified-flow path $z^{\sigma} = (1 - \sigma)z + \sigma\varepsilon$; the first $K$ conditioning latent frames of both branches are kept clean, and the DiT predicts the flow velocities $\hat{v}_{\mathrm{2D}}$ and $\hat{v}_{\mathrm{3D}}$. The flow objective $\Lflow$ is the standard rectified-flow loss: the squared error between each predicted velocity and its target $\varepsilon - z$ over the predicted frames, summed over the two branches.
The objectives of Section~\ref{sec:objectives} act on the clean 3D estimate $\hat{z}_{\mathrm{3D}} = \zThreeD^{\sigma} - \sigma\hat{v}_{\mathrm{3D}}$, decoded by the frozen 4D VAE.

\paragraph{Directional attention.}
DiT blocks compute queries, keys, and values for all tokens with shared projections but we route them by branch with asymmetric attention.
Video queries attend only to the keys and values of video tokens, whereas 3D queries attend to those of both video and 3D tokens.
Because the video branch does not attend to the 3D modality, the 3D branch can be discarded at inference, retaining the original video architecture with co-trained weights.
As 3D queries attend to video keys and values, the 3D objectives implicitly encourage video representations to support 3D state and dynamics prediction.

\paragraph{Conditioning on physical parameters.}
Because the parameter channels from Section~\ref{sec:repr} are embedded directly into the noised 3D latent, the network interacts with them solely through noise beyond the initial conditioning frames.
To provide more direct guidance, we may also condition the 3D branch on these parameters explicitly using AdaLN. Parameter-conditioned PhySpark makes video generation parameter-aware through the video queries attending to the tokens of both branches and physical parameter AdaLN on the video branch.

\subsection{Kinematic and dynamic objectives}
\label{sec:objectives}

The flow objective $\Lflow$ supervises the 3D branch in latent space, not by its physical consequences.
We therefore decode the predicted 3D state during co-training and supervise it directly with two physics losses (Figure~\ref{fig:arch}).
The \emph{kinematic loss} $\Lkin$ constrains the motion itself in the decoded trajectory and object rigidity, and the \emph{dynamic loss} $\Ldyn$ constrains what governs the motion in mechanical energy and linear momentum.

\paragraph{Decoded state.}
At noise level $\sigma$, the clean estimate $\hat{z}_{\mathrm{3D}}$ of Section~\ref{sec:coupling} is decoded by the frozen 4D VAE into a geometry video $\hat{G} = D(\hat{z}_{\mathrm{3D}})$.
$\hat{G}$ holds the decoded state $\hat{x}_{i,t}$ of every point $i$ at every frame $t$, with positions, velocities, and parameters in the normalized units of Section~\ref{sec:repr}, and inverting the normalization restores physical positions, on which the rigidity, energy, and momentum terms are evaluated.

\paragraph{Kinematic loss.}
The kinematic loss has a trajectory term and a rigidity term.
The trajectory term matches the decoded state to the ground truth $x_{i,t}$,
\begin{equation}
  \Ltraj = \avg{\ell(\hat{x}_{i,t} - x_{i,t})},
  \label{eq:traj}
\end{equation}
where $\ell$ is a regression error and $\avg{\cdot}$ averages over the points and the predicted frames. It anchors the actual trajectory, a role that the dynamic loss cannot fulfill independently. The $\phi_i$ term in $x_{i,t}$ also requires the predicted 3D state to retain constant physical parameters at every frame.

The rigidity term constrains shape as the distance between any two points of a rigid-body object is constant.
On the restored positions,
\begin{equation}
  \Lrig = \avg{\big(\norm{\hat{p}_{a,t} - \hat{p}_{b,t}} - d_{ab}\big)^{2} / \rho_j^{2}},
  \label{eq:rig}
\end{equation}
where $\avg{\cdot}$ averages over the dynamic objects $j$, the frames $t$, and a fixed set of point pairs $(a, b)$ on each object, $d_{ab}$ is the distance of the pair in the object's rest shape, and $\rho_j$ is the object's radius.
The term penalizes deformation, and the normalization by $\rho_j$ weighs small and large objects equally.

\paragraph{Dynamic loss.}
The kinematic loss constrains the state at each instant; the dynamic loss constrains how the motion evolves, with an energy and a momentum term. We take the difference of each object's decoded centroid and rotation between consecutive frames to obtain its velocity $\bar{v}_{j,t}$ and angular velocity $\omega_{j,t}$.
The system's mechanical energy and linear momentum are then
\begin{equation}
  \begin{aligned}
  \Energy_t &= \sum_{j} \Big[\tfrac{1}{2} m_j \norm{\bar{v}_{j,t}}^{2} + \tfrac{1}{2}\omega_{j,t}^{\top} I_{j,t}\, \omega_{j,t} + m_j g h_{j,t}\Big] \\
  &\quad + \tfrac{1}{2} k \delta_t^{2}, \qquad P_t = \sum_{j} m_j \bar{v}_{j,t},
  \end{aligned}
  \label{eq:energy}
\end{equation}
where $h_{j,t}$ is the centroid height, $\delta_t$ the spring extension, and the mass $m_j$, inertia tensor $I_{j,t}$, gravity $g$, and stiffness $k$ are simulation parameters. The energy includes translational, rotational, gravitational, and spring contributions where applicable. We elect to use energy and momentum for physical constraints instead of category-specific equations of motion because they depend on first-order velocity, whereas Newton's second law requires second-order acceleration which we find unstable.
The two terms penalize the deviation of energy and momentum from the ground truth,
\begin{equation}
  \LE = \avg{H(\hat{\Energy}_t - \Energy_t)}, \quad \LP = \avg{H(\hat{P}_t - P_t)},
  \label{eq:dyn}
\end{equation}
where $\hat{\Energy}_t, \hat{P}_t$ and $\Energy_t, P_t$ are evaluated on the decoded video $\hat{G}$ and on the ground truth $G$ in the units of Section~\ref{sec:repr}, $H$ is the Huber function applied per component, and $\avg{\cdot}$ averages over the frame pairs.

\paragraph{Full objective.}
Co-training minimizes the flow objective together with both losses,
\begin{equation}
  \begin{aligned}
  \Loss &= \Lflow + \Lkin + \Ldyn, \\
  \Lkin &= \lambda_{\mathrm{traj}}\Ltraj + \lambda_{\mathrm{rig}}\Lrig, \\
  \Ldyn &= \lambda_{E}\LE + \lambda_{P}\LP,
  \end{aligned}
  \label{eq:full}
\end{equation}
where $\Lflow$ contains the video and 3D flow terms (Section~\ref{sec:coupling}), and the weights $\lambda$ are given in the supplement. At high noise, the clean estimate $\hat{z}_{\mathrm{3D}}$ approximates the posterior mean over all plausible continuations, which is blurred and non-rigid.
We therefore apply both losses at intermediate noise, except the rigidity term, which constrains fine geometry and is applied only at low noise.

\section{Experiments}
\label{sec:exp}

\begin{table*}[t]
  \centering
  \caption{\textbf{Component ablation of PhySpark on the held-out episodes}; each component is added sequentially along the rows.
  3D kinematics: trajectory error, direction, rotation error, and rigidity of the predicted 3D trajectories.
  3D observables and video observables: mean absolute error of collision restitution $e$, fall gravity $g$, bounce restitution $e$, friction deceleration, spring frequency $\omega$, and spring amplitude, read from the predicted 3D trajectories and the generated videos. Pretrained and video-only models have no 3D branch (\na); the best value of each column is in bold.}
  \label{tab:heldout}
  \setlength{\tabcolsep}{2.4pt}
  \setlength{\aboverulesep}{0pt}\setlength{\belowrulesep}{0pt}
  \newcommand{\tstrut}{\rule{0pt}{2.5ex}}\newcommand{\bstrut}{\rule[-1.2ex]{0pt}{0pt}}
  \newcommand{\hstrut}{\rule[-2.55ex]{0pt}{6.45ex}}
  \resizebox{\textwidth}{!}{%
  \begin{tabular}{@{\hspace{4.5pt}}l cccc @{\hspace{4.5pt}\vline\hspace{4.5pt}} ccccccc @{\hspace{4.5pt}\vline\hspace{4.5pt}} ccccccc@{\hspace{4.5pt}}}
    \toprule
    \tstrut\bstrut & \multicolumn{4}{c@{\hspace{4.5pt}\vline\hspace{4.5pt}}}{3D kinematics} & \multicolumn{7}{c@{\hspace{4.5pt}\vline\hspace{4.5pt}}}{3D physics observables, MAE \down} & \multicolumn{7}{c}{Video physics observables, MAE \down} \\
    \cmidrule(lr{9.9pt}){2-5}\cmidrule(l{0.5pt}r{9.9pt}){6-12}\cmidrule(l{0.5pt}){13-19}
    \hstrut Model
    & \makecell{Traj.\ err.\\(m)\,\down} & \makecell{Direc-\\tion\,\up} & \makecell{Rotation\\($^\circ$)\,\down} & \makecell{Rigid-\\ity\,\down}
    & \makecell{Coll.\\$e$} & \makecell{Fall $g$\\(m/s$^2$)} & \makecell{Bounce\\$e$} & \makecell{Friction\\(m/s$^2$)} & \makecell{Spring $\omega$\\(rad/s)} & \makecell{Spring\\ampl. (m)} & \makecell{\textbf{Avg.}\\\textbf{ratio}\,\down}
    & \makecell{Coll.\\$e$} & \makecell{Fall $g$\\(m/s$^2$)} & \makecell{Bounce\\$e$} & \makecell{Friction\\(m/s$^2$)} & \makecell{Spring $\omega$\\(rad/s)} & \makecell{Spring\\ampl. (m)} & \makecell{\textbf{Avg.}\\\textbf{ratio}\,\down} \\
    \midrule
    \tstrut Pretrained
      & \na & \na & \na & \na
      & \na & \na & \na & \na & \na & \na & \na
      & 0.459 & 11.80 & 0.452 & 10.16 & 3.427 & 0.200 & 1.000 \\
    \bstrut Video-only fine-tuning
      & \na & \na & \na & \na
      & \na & \na & \na & \na & \na & \na & \na
      & 0.331 & 4.136 & 0.280 & 4.960 & 2.075 & 0.321 & 0.648 \\
    \midrule
    \tstrut 3D baseline
      & 0.598 & 0.673 & 16.26 & 0.135
      & 0.295 & 3.371 & 0.270 & 3.231 & 1.668 & 0.241 & 1.000
      & 0.313 & 3.495 & 0.302 & 5.038 & 1.678 & 0.342 & 0.618 \\
    + 3D physics inputs
      & 0.651 & 0.725 & 15.14 & 0.085
      & 0.226 & 3.491 & 0.309 & \textbf{2.967} & \textbf{0.410} & 0.234 & 0.764
      & 0.321 & \textbf{2.166} & 0.241 & 5.150 & 2.284 & 0.270 & 0.561 \\
    \bstrut + $\Lkin$
      & \textbf{0.549} & 0.736 & \textbf{14.48} & \textbf{0.062}
      & 0.060 & 3.332 & \textbf{0.179} & 3.809 & 1.742 & 0.109 & 0.649
      & 0.259 & 2.826 & 0.219 & 5.543 & 2.125 & 0.268 & 0.556 \\
    \midrule
    \rowcolor{stageorange}[4.5pt][4.5pt]\tstrut + $\Ldyn$ (PhySpark)
      & \textbf{0.549} & 0.728 & 15.97 & 0.074
      & 0.059 & 2.924 & 0.229 & 3.937 & 1.341 & \textbf{0.083} & 0.605
      & \textbf{0.236} & 2.330 & 0.233 & 5.373 & 2.093 & 0.241 & 0.523 \\
    \rowcolor{stageorange}[4.5pt][4.5pt]\bstrut Param-conditioned PhySpark
      & 0.554 & \textbf{0.757} & 16.06 & 0.067
      & \textbf{0.040} & \textbf{2.509} & 0.402 & 3.089 & 0.604 & 0.128 & \textbf{0.550}
      & 0.282 & 2.427 & \textbf{0.176} & \textbf{3.207} & \textbf{0.639} & \textbf{0.101} & \textbf{0.337} \\
    \bottomrule
  \end{tabular}}
\end{table*}

\begin{figure}[t]
  \centering
  \begin{tikzpicture}[
      font=\footnotesize,
      box/.style={draw=black!25, rounded corners=2.5pt, align=center, inner xsep=2.5pt, inner ysep=3pt, outer sep=0pt,
                  minimum height=1.2cm},
      arr/.style={-{Stealth[length=4.5pt]}, black!60, line width=0.7pt}]
    \def\wa{0.215\linewidth}\def\wb{0.365\linewidth}\def\wc{0.265\linewidth}
    \def\ga{0.058\linewidth}\def\gb{0.094\linewidth}
    \node[box, fill=stagegray, text width=\dimexpr\wa-5pt\relax, anchor=west] (pre) at (0,0)
      {\textbf{Pretrained}\\video model};
    \node[box, fill=stagegreen, text width=\dimexpr\wb-5pt\relax, anchor=west] (vft) at ($(pre.east)+(\ga,0)$)
      {\textbf{Video fine-tuning}\\videos only};
    \node[box, fill=stageblue, text width=\dimexpr\wb-5pt\relax, anchor=north] (vae) at ($(vft.south)+(0,-0.26cm)$)
      {\textbf{4D VAE training}\\point trajectories only};
    \path let \p1 = (vft.north), \p2 = (vae.south) in
      node[box, fill=stageorange, minimum width=\wc, minimum height=\y1-\y2, anchor=north west]
        (cot) at ($(vft.north east)+(\gb,0)$) {};
    \node[align=center, inner sep=0pt] at (cot.center) {\textbf{Co-training}\\paired video + 3D\\[4pt]\textbf{PhySpark}};
    \draw[arr] (pre) -- (vft);
    \draw[arr] (vft.east) -- node[above, inner sep=1.5pt, black!70] {\emph{init.}} (vft.east -| cot.west);
    \draw[arr] (vae.east) -- node[above, inner sep=1.5pt, black!70] {\emph{init.}} (vae.east -| cot.west);
  \end{tikzpicture}
  \caption{PhySpark training stages. The pretrained model is first fine-tuned on videos alone until convergence. In parallel, a 4D VAE is trained on simulated point trajectories. PhySpark is then initialized to start 2D-3D co-training. }
  \label{fig:stages}
\end{figure}
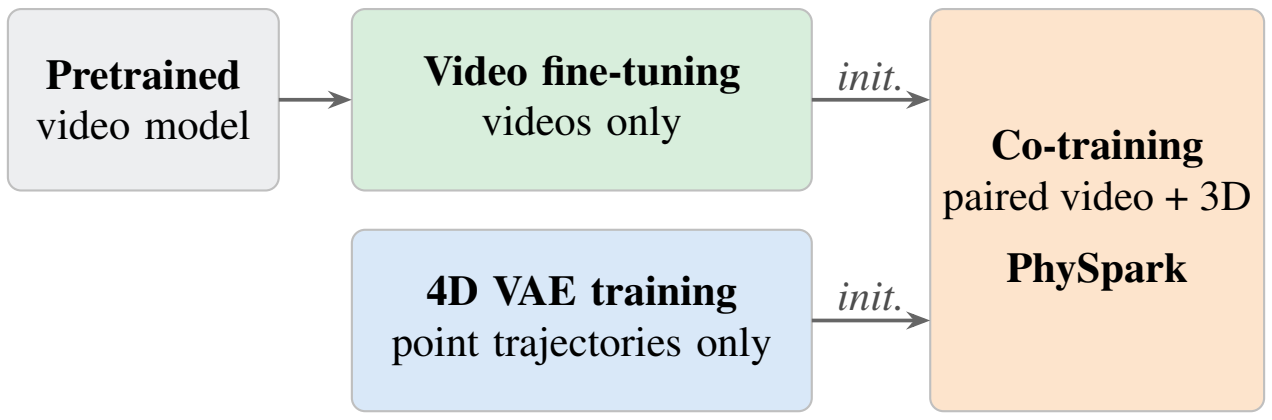
We post-train three pretrained video world models: Cosmos-Predict2.5~\cite{ali2025world}, Cosmos 3 Nano~\cite{agarwal2026cosmos}, and the Large Video Planner (LVP)~\cite{DBLP:journals/corr/abs-2512-15840}, which uses a Wan 2.1~\cite{wan2025wan} backbone adapted for robot planning. Training combines video-only adaptation, 4D VAE training, and paired 2D--3D co-training (Figure~\ref{fig:stages}). Implementation and evaluation details are provided in the supplement.

\subsection{PhySpark Dataset}
\label{sec:dataset}

The PhySpark simulation dataset is produced with Isaac Sim~\cite{gao2026nvidia} and PhysX~\cite{nvidia2020physx} in 28 scene categories spanning twelve physical families. Each of the 6,201 episodes provides three camera views, physical parameters, and scene geometry, from which we extract point trajectories. The 5,469 training episodes comprise 11.29 hours of unique physical events, with an additional 69 episodes for validation. These training episodes define the support of each parameter within its scene category, and each of the 663 held-out episodes has at least one parameter outside that support, for instance, a larger mass ratio, a stiffer spring, a steeper incline, or a longer collision chain.

\subsection{3D dynamics and video generation}
\label{sec:heldout}

We use held-out simulated events to assess how each component of PhySpark affects predicted 3D dynamics and generated videos, and whether parameter-conditioned PhySpark follows the supplied parameters. Results in Table~\ref{tab:heldout} are on the 663 held-out episodes of Section~\ref{sec:dataset}, so they measure if the model generalizes to extrapolation. More visualization of joint video-3D generation are provided in the supplement.

\paragraph{Ablation.}
We build PhySpark one component at a time on Cosmos 3 Nano, and each row of Table~\ref{tab:heldout} adds one component to the row above. The 3D baseline co-trains the 3D branch with the flow objective $\Lflow$ of Section~\ref{sec:coupling} on point position $p$ and velocities $\bar{v}, u$.
The next row adds the physical inputs $\phi$ of Section~\ref{sec:repr} with parameter conditioning inside the 3D branch, the next the kinematic loss $\Lkin$ of Section~\ref{sec:objectives}, and full PhySpark the dynamic loss $\Ldyn$. The last row is parameter-conditioned PhySpark, with the training-time attention and AdaLN paths of Section~\ref{sec:coupling}.

\paragraph{Metrics.}
We decode the predicted 3D latent with the frozen 4D VAE and compare it with the simulated trajectory in trajectory error, direction, rotation error, and rigidity.
We then measure physics observables, specifically collision restitution, fall gravity, bounce restitution, friction deceleration, and spring frequency and amplitude, fitted from the predicted 3D trajectories and compared with ground truth. Video observables are calculated through object tracking, lifting to 3D with the calibrated camera, and applying the same fitting as 3D observables, detailed in the supplement. The \emph{average ratio} summarizes the observables of a model's error relative to the 3D baseline and pretrained for video.

\begin{figure*}[t]
  \centering
  \includegraphics[width=\textwidth]{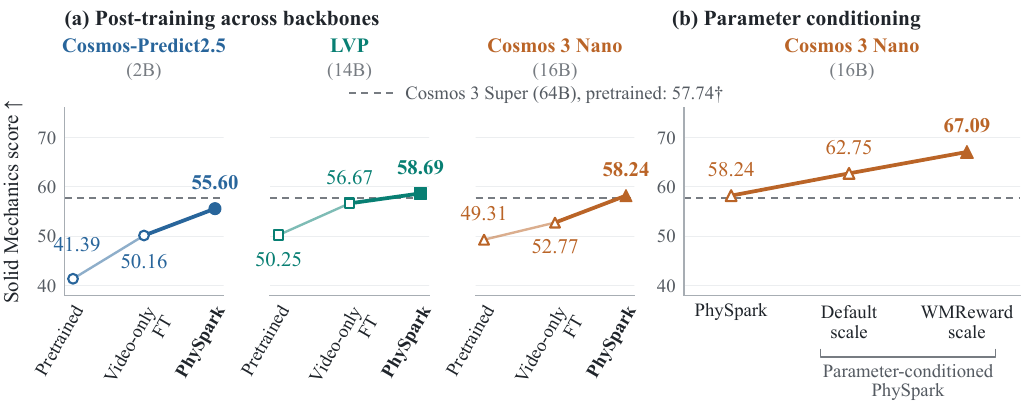}
  \caption{\textbf{Physics-IQ Solid Mechanics evaluation.}
  (a) Solid Mechanics scores across three backbones.
  (b) Cosmos 3 Nano: the connected points show PhySpark without physical parameters (58.24), parameter-conditioned PhySpark with the default, training-derived length unit (62.75), and parameter-conditioned PhySpark with a WMReward-selected length unit (67.09). $^\dagger$Gray horizontal dashed lines indicate the pretrained Cosmos 3 Super (64B) reference (57.74), evaluated under the same conditioning and scoring protocol. }
  \label{fig:physiq}
\end{figure*}

\paragraph{3D kinematics and physics observables.}
In Table \ref{tab:heldout}, with kinematic loss, the  3D kinematics such as trajectory error, path direction, rotation, and rigidity improve noticeably. However, trajectory errors average point-wise distances and do not directly measure acceleration, rebound, or oscillation; we therefore also evaluate computed physical observables. The average ratio of the 3D physics observables falls with each component from 3D baseline at 1.000 to 0.605 with PhySpark, and 0.550 with parameter conditioning. The physical inputs reduce spring frequency error fourfold and collision restitution error by 23\%. The kinematic terms act on contact and shape: bounce restitution error falls by 42\%, spring amplitude error halves, and rigidity error decreases. The dynamic terms reduce errors in fall gravity and spring amplitude. PhySpark obtains a collision restitution error a fifth of that from 3D baseline, and parameter conditioning improves further.

\paragraph{The gains transfer to video.}
The video branch in PhySpark receives physical supervision implicitly or explicitly. We find that the average video physics observable errors drop consistently with ablated components compared to the pretrained model. Video-only fine-tuning removes 35\% of the pretrained error on average. Co-training then removes a further 19\% with PhySpark trained weights and the video inference path unchanged. The fall-gravity error of the pretrained model, 11.80~m/s$^2$, exceeds $g$ itself. From video-only fine-tuning to PhySpark, fall-gravity error falls by 44\%, collision restitution error by 29\%, and spring amplitude error by 25\%. With parameter conditioning, spring frequency error decreases by a factor of 3.3, spring amplitude error falls to 0.101 m, and friction error decreases by 40\%. The average ratio falls by a further 36\% (0.523 to 0.337). Our two models are complementary: PhySpark makes the predicted video more physically accurate without additional inputs, and parameter conditioning further lowers the error with extra control from the physical parameters.

\paragraph{Physical parameters controlled video dynamics.}
With parameter conditioning, we test whether the predicted video follows the input physical parameters under a sweep of different values. We observe that the generated 3D trajectories and videos vary with  different physical parameters, such as restitution and spring coefficient, with correlation to the underlying physics law (see the supplement).

\subsection{Physics-IQ}
\label{sec:physiq}

We use Physics-IQ~\cite{DBLP:conf/wacv/MotamedCSJG26} to assess whether what PhySpark learns in simulation generalizes to real video.
We focus on the Solid Mechanics scenarios, the largest category in Physics-IQ and the domain closer to our simulations. The overall score and the other four categories, which lie beyond the training domain, are reported in the supplement.

\paragraph{PhySpark Results.}
For each backbone, we compare the pretrained model, its video-only checkpoint fine-tuned on simulated videos until convergence, and PhySpark obtained through subsequent 2D--3D co-training. Across all three backbones, PhySpark improves Solid Mechanics scores over video-only fine-tuning by up to 10.8\% (Figure~\ref{fig:physiq}), while retaining the same video inference architecture and inputs without physical parameters (Section~\ref{sec:coupling}). Cosmos-Predict2.5 achieves the largest absolute gain over its pretrained baseline, improving by 14.21 points. Notably, PhySpark raises the 16B Cosmos 3 Nano to 58.24, matching the 64B pretrained Cosmos 3 Super reference (57.74). This result suggests that physics-aligned post-training can help a smaller model close the physical prediction gap to a substantially larger model. The improvement is also reflected in the generated motion: in Figure~\ref{fig:teaser}, the pretrained model incorrectly makes a ball rise again after landing on a pillow, whereas PhySpark correctly keeps it at rest.

\paragraph{Parameter-conditioned PhySpark and scale selection.}
We use GPT-6 Astra~\cite{openai2026gpt6astra} to estimate physical parameters from the conditioning frames and captions, keeping these estimates fixed across scale settings.
On Cosmos 3 Nano, parameter-conditioned PhySpark achieves a Solid Mechanics score of 62.75 with the default training-derived scale, compared with 58.24 for PhySpark.
Selecting among videos generated at five candidate scales using WMReward~\cite{DBLP:conf/cvpr/YuanZFBHHHBDR26} further increases the score to 67.09.
Qualitative examples show more plausible contact behavior with parameter conditioning and improved motion speed and timing with scale selection.
Protocol details and visual comparisons are provided in the supplement.
\subsection{Transfer to Robot Learning}
\label{sec:robot}

\begin{table}[t]
  \centering
  \caption{\textbf{Physical prediction and robot transfer on Cosmos 3 Nano}, PhySpark against the pretrained model. Stack fall video prediction: percentage of scenes whose generated video ends in the simulated outcome. RoboTwin 2.0: closed-loop success (\%) of single-task policies on 100 fixed scenes per task.
  $\Delta$ is in percentage points.}
  \label{tab:robotwin}
  \small
  \begin{tabular}{@{}lccc@{}}
    \toprule
    & Pretrained & PhySpark & $\Delta$ \\
    \midrule
    \multicolumn{4}{@{}l}{\emph{Stack fall video prediction: outcome accuracy (\%)} \up} \\
    Two cubes (100 scenes) & 50.0 & \textbf{97.0} & $+47.0$ \\
    Three cubes (70 scenes) & 38.6 & \textbf{91.4} & $+52.9$ \\
    \midrule
    \multicolumn{4}{@{}l}{\emph{RoboTwin 2.0: success rate (\%)} \up} \\
    Stack Blocks Two & 86 & \textbf{98} & $+12$ \\
    Stack Blocks Three & 78 & \textbf{87} & $+9$ \\
    Stack Bowls Two & 87 & \textbf{95} & $+8$ \\
    Stack Bowls Three & 73 & \textbf{85} & $+12$ \\
    \quad Mean, stacking tasks & 81.0 & \textbf{91.3} & $+10.3$ \\
    \addlinespace[3pt]
    Dump Bin Bigbin & 89 & \textbf{93} & $+4$ \\
    Place Object Basket & 74 & \textbf{75} & $+1$ \\
    Place Empty Cup & 84 & \textbf{96} & $+12$ \\
    \quad Mean, other tasks & 82.3 & \textbf{88.0} & $+5.7$ \\
    \midrule
    Mean over the seven tasks & 81.6 & \textbf{89.9} & $+8.3$ \\
    \bottomrule
  \end{tabular}
\end{table}

Using the PhySpark-tuned Cosmos 3 Nano from Section~\ref{sec:physiq}, we evaluate the physical correctness of its video predictions and its correlation to robot learning in Table~\ref{tab:robotwin}. We first compare PhySpark and the pretrained model on an OOD stack fall video prediction test, assessing whether their generated videos correctly predict whether stacks \textbf{fall or remain stable}. We then evaluate robotic learning on RoboTwin 2.0~\cite{DBLP:journals/corr/abs-2506-18088}, a simulated benchmark for bimanual manipulation~\cite{DBLP:conf/cvpr/MuCCPLGLYZXLXDL25}, measuring closed-loop success on seven tasks, including the four stacking tasks and three other contact-support tasks. We fine-tune PhySpark Cosmos 3 Nano and the pretrained model to predict the video plan and its action jointly, following the official Cosmos 3 recipe~\cite{agarwal2026cosmos} and using 50 RoboTwin demonstrations per task.

\begin{figure}[t]
  \centering
  \includegraphics[width=\linewidth]{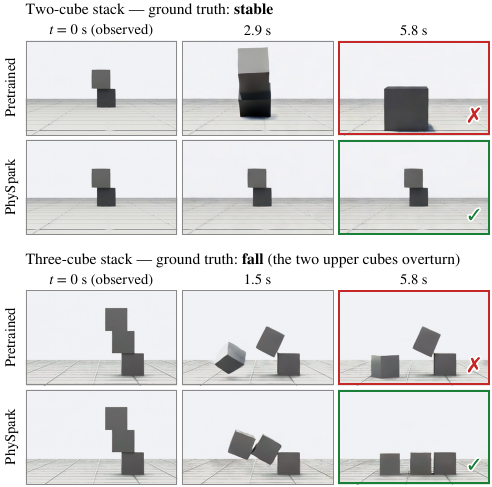}
  \caption{\textbf{Stack fall video prediction.} PhySpark reproduces both simulated outcomes. The pretrained model moves the stable stack, and the tipped block hangs without support.}
  \label{fig:robot}
\end{figure}

\paragraph{Stack fall video prediction.}
In Figure~\ref{fig:robot}, the pretrained model fails to preserve the stable stacks, while PhySpark preserves all 56 stable cases and reproduces 105 of 114 falling cases in Table~\ref{tab:robotwin}. In the 46 cases where the fall is not yet visible in the observed frames, PhySpark predicts 38 outcomes correctly, versus 16 for the pretrained model. This experiment supports physical reasoning about stack stability outside the PhySpark training data, which contain no falling stacks.

\begin{figure}[t]
  \centering
  \includegraphics[width=\linewidth]{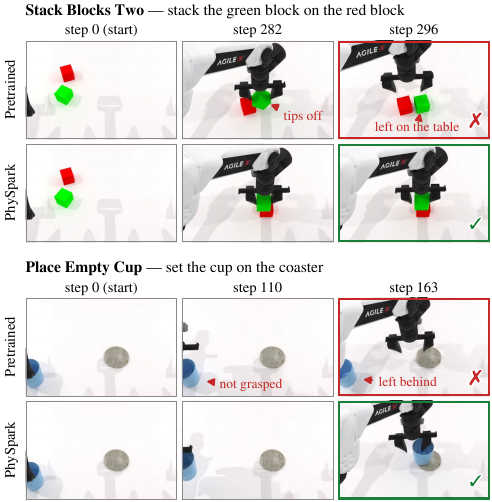}
  \caption{\textbf{RoboTwin rollouts of the pretrained and the PhySpark policy in the same scene}.
  The pretrained policy releases the green block beyond the support of the red one causing the green block to tip off, and raises its gripper without the cup; PhySpark completes both tasks.}
  \label{fig:robot_qual}
\end{figure}

\paragraph{RoboTwin policies.}
The PhySpark policy outperforms the pretrained policy as shown in Table~\ref{tab:robotwin} and raises mean success from 81.6\% to 89.9\%. The gain reaches $+10.3$ points on the four stacking tasks depending on the support that the stack fall video prediction tests. As shown in Figure~\ref{fig:teaser} and \ref{fig:robot_qual}, the pretrained policy places the top block at incorrect locations without support and misses the contact with the cup, whereas the PhySpark policy completes the tasks. Together, these results demonstrate that PhySpark's 2D--3D co-training improves physical prediction in video, and that this benefit carries over to downstream robotic tasks.

\section{Conclusion}
\label{sec:conclusion}
We present PhySpark, a post-training framework for video world models that combines a shared generative backbone with physically grounded supervision, without requiring a 3D branch at inference. Our evaluations demonstrate improved motion prediction in simulation, physical accuracy of generated videos, and downstream robotic task success. However, our training data consist of idealized rigid-body events, covering only a subset of real-world physical interactions. Transfer to robotics has been demonstrated on relatively simple manipulation tasks involving contact and support. Parameter-conditioned PhySpark also depends on the supplied physical parameters and scale, whose uncertainty may affect prediction accuracy. Future work will focus on extending PhySpark to deformable objects, fluids, and more complex physical interactions, and exploring transfer to more demanding robotic manipulation tasks. We also aim to make parameter-conditioned PhySpark more robust to uncertainty in physical parameters and scale, improving prediction reliability in unfamiliar environments.

\section*{LLM Usage Statement}
In this work, we used LLMs to assist with manuscript editing, grammar checking, figure preparation, literature review, coding, and experiment for estimating physical parameters. We have not used generative AI tools for dataset creation, ideation and other experiments. We have reviewed all AI-assisted work. LLM-generated code was verified and tested for correctness by the authors. We take responsibility for the final content of this work, including text, claims or artifacts produced with the aid of generative AI.

{
    \small
    \bibliographystyle{ieeenat_fullname}
    \bibliography{main}
}

\makeatletter\@ifundefined{nolinenumbers}{\newenvironment{nolinenumbers}{}{}}{}\makeatother
\clearpage

\maketitlesupplementary

\appendix
\docappendixnumbering
\counterwithin{figure}{section}
\renewcommand{\thefigure}{\thesection\arabic{figure}}

\newcommand{\suppsec}[2]{\par\addvspace{5pt}\noindent\hyperref[#1]{\textbf{\makebox[1.5em][l]{\ref*{#1}}#2}}\dotfill\pageref{#1}\par}
\newcommand{\suppsub}[2]{\noindent\hspace{1.5em}\hyperref[#1]{\makebox[2.1em][l]{\ref*{#1}}#2}\dotfill\pageref{#1}\par}
\section*{Contents}
{\small
\suppsec{app:sun}{Method details}
\suppsub{app:codec}{4D VAE}
\suppsub{app:coupling}{Coupling of the two branches}
\suppsub{app:objectives}{Objectives}
\suppsub{app:config}{Implementation details}
\suppsec{app:dataset}{PhySpark dataset}
\suppsub{app:data_composition}{Composition and contents}
\suppsub{app:data_splits}{Splits and out-of-distribution parameters}
\suppsub{app:data_points}{Point representation and sampling}
\suppsec{app:eval}{Evaluation on the held-out episodes}
\suppsub{app:eval_kin}{3D kinematics}
\suppsub{app:eval_joint}{Generated video and 3D joint prediction}
\suppsub{app:eval_obs}{3D physics observables}
\suppsub{app:eval_video}{Video physics observables}
\suppsub{app:eval_episodes}{Episodes of each column}
\suppsec{app:align}{Video--3D alignment and attention analysis}
\suppsub{app:alignpairs}{Alignment of generated video and 3D motion}
\suppsub{app:attention}{Attention correspondence}
\suppsec{app:sweeps}{Video dynamics controlled by physical parameters}
\suppsec{app:physiq}{Physics-IQ: protocol, results, and visual comparisons}
\suppsub{app:physiq_protocol}{Protocol}
\suppsub{app:physiq_param}{Parameter conditioning and scale selection}
\suppsub{app:physiq_results}{Complete results}
\suppsub{app:physiq_visual}{Visual comparisons}
\suppsec{app:robot}{Robot transfer: protocol and complete results}
\suppsub{app:robot_fall}{Stack fall video prediction}
\suppsub{app:robot_policies}{Joint video--action policies}
\suppsub{app:robot_frozen}{Action learning with a frozen video backbone}
}

\section{Method details}
\label{app:sun}

\subsection{4D VAE}
\label{app:codec}

\paragraph{Architecture.}
Each backbone uses a 4D VAE built on the video VAE of its video branch, so that the 3D latent $\zThreeD \in \R^{T'\times(H/s)\times(W/s)\times d}$ has the latent frames of the video latent, $T' = 1 + (T - 1)/r$, with spatial compression $s$, temporal compression $r$, and $d$ latent channels.
A clip of $T = 93$ frames on the $64 \times 128$ grid gives 24 latent frames, of $8 \times 16$ cells with the VAE of Cosmos-Predict2.5~\cite{ali2025world} and LVP~\cite{DBLP:journals/corr/abs-2512-15840} ($s = 8$, $r = 4$, $d = 16$) and of $4 \times 8$ cells with that of Cosmos 3 Nano~\cite{agarwal2026cosmos} ($s = 16$, $r = 4$, $d = 48$). The time unit of Section~\ref{sec:repr} is the duration of one latent frame, $\tau =r/30$~s $= 4/30$~s, so a normalized velocity is the displacement over one latent frame in units of $S$.

\paragraph{Initialization and training.}
The 4D VAE starts from the pretrained video VAE weights.
Its first convolution receives the three position channels in place of the color channels, and the other 13 channels of the state (velocities and parameters) enter through a parallel convolution that is initialized at zero; the last convolution is extended in the same way.
All weights are then trained on the training episodes with the kinematic loss of Section~\ref{sec:objectives} applied to the reconstruction, together with terms that keep the decoded velocities consistent with the motion of the decoded positions.
For Cosmos 3 Nano, the 4D VAE is built on the Wan 2.2 VAE~\cite{wan2025wan} and trained with AdamW (learning rate $10^{-4}$, later $5 \times 10^{-5}$); we keep the checkpoint with the lowest validation loss.
The 4D VAE of Cosmos-Predict2.5 and LVP is built in the same way on the Wan 2.1 VAE~\cite{wan2025wan}.

\begin{figure*}[t]
  \centering
  \includegraphics[width=\textwidth]{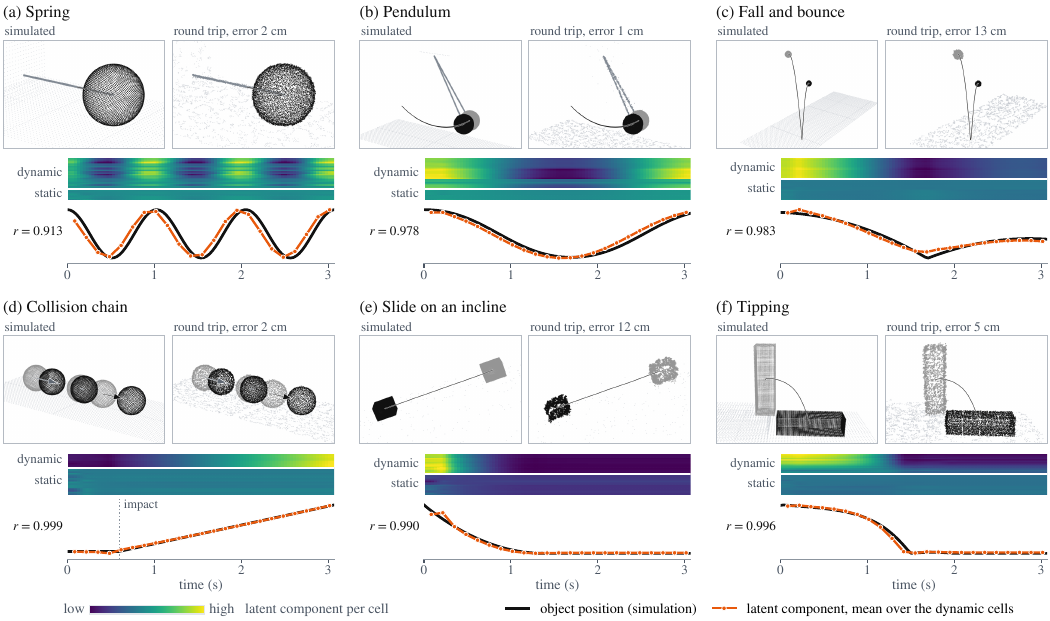}
  \caption{\textbf{Round trip and latent of the 4D VAE.}
  Six held-out episodes encoded by the frozen 4D VAE of Cosmos 3 Nano.
  Panels (a--c, e, f) show the object at the median correlation of its scene category; (d) shows the last sphere of a collision chain, chosen because it rests until the chain is struck.
  Top: the simulated points and their round trip $D(E(G))$, seen by the camera of the episode at the first frame (gray) and at the last frame (black), with the path of the object's centroid; in (d) every moving sphere has a path with an arrowhead.
  The error is the mean distance between the decoded and the simulated points of the object over the clip.
  Middle: the latent component of every cell over time, one row per cell, for the cells of the object (dynamic) and the cells that hold only static points (static).
  Bottom: the position of the object along its main direction of motion (black) and the mean component over its cells (orange, one dot per latent frame), both standardized, with their Pearson correlation $r$.}
  \label{fig:latent}
\end{figure*}

\paragraph{VAE round trip.}
The top row of each panel of Figure~\ref{fig:latent} compares the simulated state of a held-out episode with its round trip $D(E(G))$ through the frozen 4D VAE of Cosmos 3 Nano.
The decoded objects keep their shape and follow the simulated motion paths.
Over the 663 held-out episodes, the median reconstruction error of the moving points is 8.3~cm, and the median rigidity error is 0.007.
The static points are reconstructed less precisely than the moving points (34.8 against 10.6~cm in the mean); the trajectory error of Table~\ref{tab:kin_reference} averages over all points.

\paragraph{The latent follows the motion of each object.}
The object-aware layout of Section~\ref{sec:repr} gives each object its own rows of the geometry video.
A latent cell compresses an $s \times s$ block of this grid over $r$ frames, so cells hold the points of an object or of the static scene, and we can ask what the cells of an object encode. We compute the first principal component of each object's latent features and track its variation over the episode. In Figure~\ref{fig:latent}, lower rows, the component oscillates with the spring and the pendulum, turns at the bounce, stays flat until the collision chain is struck, and settles when the sliding and the tipping block come to rest. The cells that hold only static points vary much less, with an amplitude only 7\% of that of the object's cells in the median. The 3D latent is therefore a map in which each object keeps its cells and these cells change with its motion, so denoising it with the video backbone amounts to predicting how each object moves from one latent frame to the next.

\subsection{Coupling of the two branches}
\label{app:coupling}

\paragraph{Initialization.}
2D-3D co-training starts from the video-only fine-tuned model, low-rank adapters included, and the 3D branch is initialized from its weights.
The patch embedding and the output head of the 3D branch, both linear layers, start as copies of the video ones. We find that this initialization from video weights is essential to a satisfactory 3D prediction performance, which corroborates the correlation and synergy between them.
The 3D tokens use the positional encoding of the video tokens, with the same temporal indices and with spatial indices shifted outside the video grid.

\paragraph{Physics-parameter AdaLN.}
For the conditioning path of Section~\ref{sec:coupling}, an MLP encodes the parameters $\phi_i$ of each point, in the normalized units of Section~\ref{sec:repr}; a linear projection per DiT block maps the encoding to offsets of the timestep modulation (shift, scale, and gate).
For the video tokens of parameter-conditioned PhySpark, which belong to no single point, the encoding is averaged over the points of the scene. Projections start at zero, so the parameters initially leave the tokens unchanged.

\subsection{Objectives}
\label{app:objectives}

\paragraph{Rigidity term.}
The point pairs of Eq.~\eqref{eq:rig} form a fixed graph on each object: four anchor points far apart on its rest shape, the six edges between them, and four edges from every other point to the anchors ($4n - 10$ pairs for $n$ points).
The distances to four anchors fix the position of a point, so the graph is rigid.
The radius $\rho_j$ is the root-mean-square distance of the points of the rest shape from their centroid.

\paragraph{Energy and momentum.}
In Eq.~\eqref{eq:energy}, the rotation of an object is obtained by aligning its rest shape in the object's local coordinate frame to its decoded points, $I_{j,t}$ is its solid inertia tensor rotated into the world frame, and the centroid of its points stands in for its center of mass; all dynamic objects are spheres or boxes of uniform density, for which the two differ by at most 3.5\% of the object radius.
The Huber function $H$ of Eq.~\eqref{eq:dyn} has threshold 1 in the normalized units.

\paragraph{Loss weights and schedule.}
Table~\ref{tab:loss_weights} lists the weights of Eq.~\eqref{eq:full} for the Cosmos 3 Nano models of Table~\ref{tab:heldout} in their co-training stage.
Each weight is calibrated so that the gradient norm of its term on the trainable weights is a fixed fraction of that of the 3D flow term (the targets of the table).
The video and 3D terms of $\Lflow$ have equal weight. The 3D flow term and the energy and momentum terms are ramped linearly to their full weight over the first 300 and 500 updates, and each term is applied in the range of noise levels $\sigma \in [0, 1]$ given in the table.

\begin{table}[h]
  \centering
  \caption{\textbf{Loss weights of the Cosmos 3 Nano models} of Table~\ref{tab:heldout}.
  Target: gradient norm of the term relative to the 3D flow term, to which the weight is calibrated; the trajectory and rigidity terms share one target and one weight.
  Param-cond.: parameter-conditioned PhySpark.
  $\sigma$: noise levels at which the term is applied.}
  \label{tab:loss_weights}
  \footnotesize
  \setlength{\tabcolsep}{3pt}
  \begin{tabular}{@{}lcccc@{}}
    \toprule
    Term & Target & PhySpark & Param-cond. & $\sigma$ \\
    \midrule
    Trajectory, $\lambda_{\mathrm{traj}}$ & \multirow{2}{*}{0.2} & 0.38 & 0.37 & $(0.3, 0.7]$ \\
    Rigidity, $\lambda_{\mathrm{rig}}$ & & 0.38 & 0.37 & $[0, 0.3]$ \\
    Parameter channels & 0.1 & 0.013 & 0.013 & $(0.3, 0.7]$ \\
    Energy, $\lambda_{E}$ & 0.2 & $1.1 \times 10^{3}$ & $1.9 \times 10^{3}$ & $[0.3, 0.7]$ \\
    Momentum, $\lambda_{P}$ & 0.1 & 79 & 111 & $[0.3, 0.7]$ \\
    \bottomrule
  \end{tabular}
\end{table}

\subsection{Implementation details}
\label{app:config}

Every backbone is post-trained in the three stages of Figure~\ref{fig:stages}: video-only fine-tuning, 4D VAE training (Appendix~\ref{app:codec}), and co-training initialized from both.
The DiT is adapted through rank-32 low-rank adapters on its attention and MLP projections; the video VAE and, during co-training, the 4D VAE are frozen.

\paragraph{Cosmos 3 Nano.}
DiT training stages use clips of 93 frames at $832 \times 480$, whose first five frames, two latent frames, are the conditioning frames and stay clean, and AdamW with learning rate of $10^{-4}$ and gradient clipping at 0.1. Video-only fine-tuning trains at noise-level shift 5 for 4,000 iterations. Co-training runs in two stages of 1,500 updates each, with noise-level shifts of 5 and 2, respectively; kinematic and dynamic losses are applied more frequently in the second stage.

\paragraph{Cosmos-Predict2.5 and LVP.}
Both use the Wan 2.1-based 4D VAE of Appendix~\ref{app:codec}. Cosmos-Predict2.5 is trained on clips of 93 frames at $1280 \times 704$; its co-training, at noise-level shift 5 and then 2, uses AdamW (learning rate $2.2 \times 10^{-5}$, weight decay $10^{-3}$, gradient clipping at 0.1) and loss weights calibrated to the targets of Table~\ref{tab:loss_weights}, and we evaluate the exponential moving average of its weights. LVP is trained on clips of 49 frames at $832 \times 480$.

\section{PhySpark dataset}
\label{app:dataset}

\subsection{Composition and contents}
\label{app:data_composition}

Table~\ref{tab:corpus} lists the 6,201 episodes of Section~\ref{sec:dataset} by physical family and partition.

\begin{itemize}[leftmargin=*,itemsep=1pt,topsep=2pt]
  \item \textbf{Videos.} Each episode is rendered from three cameras at $1280 \times 720$ pixels, with 100 to 300 frames at 30 frames per second. The 18,603 videos are three observations of each of 6,201 trajectories, not 18,603 independent events.
  \item \textbf{Objects.} An episode contains one to eleven dynamic rigid objects, together with static supports and connectors (springs and rods).
  \item \textbf{Simulation.} The physics step rate is 120, 240, or 480~Hz, depending on the scene, and is independent of the frame rate.
  \item \textbf{Parameters.} Within a physical family, the parameters (masses, friction and restitution coefficients, spring stiffness, lengths, angles, and initial speeds) are sampled independently, which keeps their pairwise correlations small (median $|r| = 0.06$).
  \item \textbf{States.} Besides its videos, an episode provides the simulator states (positions, orientations, and linear and angular velocities in SI units, recorded from the simulator), the camera parameters, the physical parameters and materials, and the initial scene geometry.
\end{itemize}

\begin{table}[h]
  \centering
  \caption{\textbf{Episodes of the PhySpark dataset} by physical family and partition.}
  \label{tab:corpus}
  \footnotesize
  \begin{tabular}{@{}lrrr@{}}
    \toprule
    Physical family & Train & Validation & Test \\
    \midrule
    Pairwise collisions & 586 & 9 & 54 \\
    Collision chains and cradles & 547 & 3 & 52 \\
    Falling and floor contact & 543 & 6 & 80 \\
    Pendula & 474 & 6 & 43 \\
    Spring oscillation & 502 & 6 & 39 \\
    Flat surface motion & 501 & 6 & 29 \\
    Inclined plane motion & 334 & 6 & 43 \\
    Surface path transitions & 850 & 3 & 102 \\
    Target impacts and rebounds & 411 & 9 & 56 \\
    Domino cascades & 109 & 3 & 72 \\
    Stack stability & 171 & 3 & 57 \\
    Tipping & 441 & 9 & 36 \\
    \midrule
    Total & 5,469 & 69 & 663 \\
    \bottomrule
  \end{tabular}
\end{table}

\subsection{Splits and out-of-distribution parameters}
\label{app:data_splits}

The split is made at the level of episodes, so all camera views and temporal windows of an episode belong to one partition.
The training episodes define the support of every physical parameter within its scene category, and each of the test episodes has at least one parameter outside this support, while its other parameters can lie inside.
For example, the mass ratio of pairwise collisions is 1 to 3 in the training episodes and 3.25 to 6 in the held-out ones, whereas the incline angles overlap (10 to $34^\circ$ against 16 to $45^\circ$).
Collision chains are also held out in the number of objects: the training chains and cradles have three, and ten of the 55 held-out chains have four or five.
The validation set holds three episodes from each of the 23 scene categories for loss monitoring and checkpoint selection.

\subsection{Point representation and sampling}
\label{app:data_points}                                  

The 3D points are built from the object poses that the simulator records at every frame. Each point is assigned once to a fixed location on a surface and then moves with that surface. Point $i$ is therefore the same physical point in all frames. A frame holds $N = 8{,}192$ points in world coordinates, one for each cell of the $64 \times 128$ grid of Section~\ref{sec:repr}. Half of the points belong to the dynamic objects, and each object receives whole rows of the grid. The surface of an object is sampled once, in the object's own coordinate frame, and these samples $\{q_i\}$ are its rest shape. At frame $t$, point $i$ is at $p_i(t) = R(t)\,q_i + o(t)$, where $R$ and $o$ are the recorded rotation and position of the object. The other half belongs to the static supports, such as the floor and the ramps. A connector has no recorded pose, so its points are computed in every frame from its two ends: the fixed anchor and the recorded attachment point on the object. Each point stays at the same fraction of the connector's length, so it also remains the same point of the connector. These points are sampled once, and the order is maintained through frames, so the bijection $\pi$ of Section~\ref{sec:repr} assigns each point to the same grid cell in each frame.

\raggedbottom
\section{Evaluation on the held-out episodes}
\label{app:eval}

\begin{figure*}[t]
  \centering
  \includegraphics[width=\textwidth]{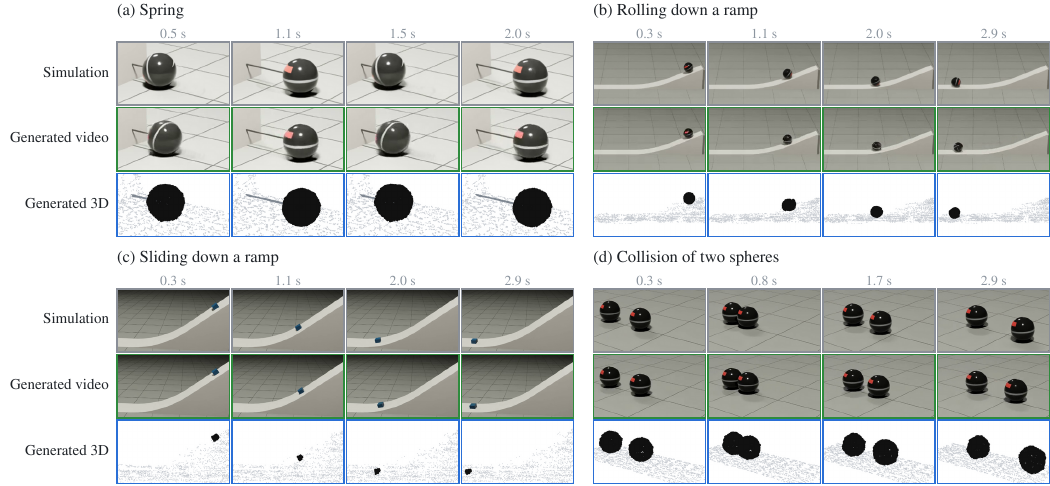}
  \caption{\textbf{Generated video and generated 3D state on held-out episodes.}
  Rows: the simulated video, the generated video, and the 3D state generated in the same sampling run, with objects in black and static points in gray, displayed at the same timestamps.}
  \label{fig:joint_pred}
\end{figure*}

This appendix defines the columns of Table~\ref{tab:heldout} and lists the episodes behind each of them.

\paragraph{Sampling.}
Each model continues every one of the 663 held-out episodes from the first five frames of one camera view and generates the following 88 frames, 2.9~s of the event at 30 frames per second.
It samples the 93 frames at $832 \times 480$ with 35 UniPC steps, shift 5. The co-trained models denoise the 3D latent jointly with the video, but without video-to-3D attention, thus representing the same inference process on real videos.

\subsection{3D kinematics}
\label{app:eval_kin}

Let $\hat{p}_{i,t}$ and $p_{i,t}$ denote the predicted and the simulated position of point $i$ in frame $t$.
Each column is the mean over the held-out episodes.

\begin{itemize}[leftmargin=*,itemsep=1pt,topsep=2pt]
  \item \textbf{Trajectory error:} the mean distance $\norm{\hat{p}_{i,t} - p_{i,t}}$ over the generated frames and all points of the scene.
  \item \textbf{Direction:} the mean cosine between the predicted step $\hat{p}_{i,t+1} - \hat{p}_{i,t}$ and the simulated step $p_{i,t+1} - p_{i,t}$, over the generated frames.
  \item \textbf{Rotation error:} per object, a least-squares rigid fit gives the rotation that carries its points in the first simulated frame onto its predicted points in frame $t$, and likewise onto its simulated points; the error is the angle between the two rotations, averaged over the generated frames and the objects.
  \item \textbf{Rigidity:} Eq.~\eqref{eq:rig} evaluated on the prediction with the point pairs of Appendix~\ref{app:objectives}, averaged over the generated frames and the objects.
\end{itemize}

\paragraph{Reference values.}
Table~\ref{tab:kin_reference} gives two references of the \emph{VAE round trip} $D(E(G))$ encoded and decoded by the frozen 4D VAE. \emph{No motion} holds the last conditioning frame fixed, which is rigid and has no direction. The 3D baseline predicts the motion channels $[p_i, \bar{v}_j, u_i]$ of Eq.~\eqref{eq:state} only, whereas the other models share the VAE with all channels and a more accurate roundtrip.

\begin{table}[h]
  \centering
  \caption{\textbf{Reference values for the 3D kinematics columns} of Table~\ref{tab:heldout}, on the same 663 held-out episodes.}
  \label{tab:kin_reference}
  \footnotesize
  \setlength{\tabcolsep}{3pt}
  \begin{tabular}{@{}lcccc@{}}
    \toprule
    Reference & \makecell{Traj.\ err.\\(m)\,\down} & \makecell{Direc-\\tion\,\up} & \makecell{Rotation\\($^\circ$)\,\down} & \makecell{Rigid-\\ity\,\down} \\
    \midrule
    Round trip, 4D VAE (3D baseline) & 0.253 & 0.929 & 3.53 & 0.100 \\
    Round trip, 4D VAE (all channels) & 0.223 & 0.969 & 1.48 & 0.020 \\
    No motion & 1.152 & \na & 20.42 & 0.000 \\
    \bottomrule
  \end{tabular}
\end{table}

\subsection{Generated video and 3D joint prediction}
\label{app:eval_joint}

\paragraph{The video and the 3D state follow the simulation.}
Figure~\ref{fig:joint_pred} shows the PhySpark generation on the held-out episodes simulated with different physical parameters in spring stiffness, incline angle, and mass ratio of the pairwise collision outside the training support. The video and the 3D state come from the same sampling run in a joint prediction.
The sphere on the spring turns when the simulated one does (a), the sphere rolls, and the block slides down the ramp to its floor as in the simulation (b, c), and after the two spheres meet, one is sent back, and the other slows down in both branches (d).
Over the generated frames, the image positions of an object in the generated video, in the projected 3D state, and in the simulation are 2 to 18 pixels apart on average, in frames of $832 \times 480$ pixels.

\subsection{3D physics observables}
\label{app:eval_obs}

The observable columns report the quantity that governs each scenario, which the trajectory error averages away.
Each observable is read from the trajectory of the object center, once from the prediction and once from the simulation with the same estimator; the error of an episode is the absolute difference between the two read-outs, and a cell of Table~\ref{tab:heldout} is its mean over the episodes of the column.

\paragraph{Tracks.}
The predicted track of an object is the centroid of its predicted points in each frame, and the simulated track is its simulated center of mass (Appendix~\ref{app:objectives}). Positions are in meters with the $z$ axis up, and consecutive frames are $\Delta t = 1/30$~s apart.

\paragraph{Finite differences.}
Velocities and accelerations are finite differences of block means, which suppress the frame-to-frame jitter of the decoded points.
With $\bar{x}_b$ the mean position over the $b$-th block of three consecutive frames and $h = 3\Delta t$,
\begin{equation*}
  v_b = \frac{\bar{x}_{b+1} - \bar{x}_{b-1}}{2h}, \qquad a_b = \frac{\bar{x}_{b+1} - 2\bar{x}_{b} + \bar{x}_{b-1}}{h^{2}}.
\end{equation*}
The mean velocity of a window is the difference between the mean positions of its last and of its first three frames, divided by the time between them, and its mean acceleration $\bar{a}$ is the mean of $a_b$ over its blocks.

\paragraph{Collision restitution.}
For a collision of two objects, each track locates its own impact time as the common break point of two continuous piecewise-linear fits, one per object, to the positions along the collision normal $n$ of the simulation.
The velocity of an object before and after the impact is its mean velocity over a window of steady motion on that side.
With $v_k^{-}$ and $v_k^{+}$ the velocities of object $k$ before and after the impact,
\begin{equation*}
  e = -\frac{(v_1^{+} - v_2^{+})\cdot n}{(v_1^{-} - v_2^{-})\cdot n}.
\end{equation*}

\paragraph{Fall gravity.}
For an object that falls onto the floor, each track detects its own impacts as the local minima of its height $z$ that are reached by a descent and left by a rise.
The fall gravity is $g = -\bar{a}_z$ over the first drop of the track, from the first generated frame to two frames before its first impact, which avoids the instability in simulation around the impact.

\paragraph{Bounce restitution.}
For every impact of the track, the vertical velocities $v_z^{-}$ and $v_z^{+}$ are the mean velocities over windows before and after the contact, and $e = -v_z^{+}/v_z^{-}$; the read-out is the mean over the impacts.

\paragraph{Friction deceleration.}
For a block that slides to stop on a flat surface, the measurement uses the generated frames in which the simulated block moves and the direction $u$ of its displacement. The deceleration is $-\bar{a}_u$ along $u$ over the frames.

\paragraph{Spring frequency and amplitude.}              
For a block on a spring, $y$ is the displacement of the track along the spring axis over the generated frames. The frequency $\omega$ comes from a linear least-squares fit of $a_b = -\omega^{2}\bar{y}_b - c\,v_b + a_0$ to the blocks, where $c$ absorbs damping and $a_0$ a constant offset. The amplitude is $\sqrt{2}$ times the standard deviation of $\bar{y}_b$.

\subsection{Video physics observables}
\label{app:eval_video}

The video columns report the same observables, read from the generated video in three steps: the object is tracked in the image, its image position is lifted to 3D, and the estimators of Appendix~\ref{app:eval_obs} are applied to the lifted track against the same reference from the simulation.
A video column and the 3D column of an observable therefore measure the same quantity.

\paragraph{Tracking.}
Each scored object is segmented in the 93 frames by SAM~2.1~\cite{ravi2024sam2}, prompted in the first frame with the silhouette of the object.
The silhouette is the projection of the simulated points of the object through the calibrated camera of the episode. The image position of the object in a frame is the centroid of its mask.

\paragraph{Lifting.}
The image position is lifted to 3D on a plane fixed by the simulated trajectory of the object. The plane is either horizontal if the height of the object varies little, e.g. collisions and springs on a flat surface, or vertical if it contains the trajectory to within 1~cm, e.g. falls. The lifted position is the intersection of the camera ray through the mask centroid with this plane. The simulated object centers, projected into the image and lifted back, are recovered to within 1~cm.

\subsection{Episodes of each column}
\label{app:eval_episodes}

An episode enters a column when the observable can be read from the simulation and from the prediction of every model of its block: the five models with a 3D branch for the 3D columns and all seven models for the video columns.
All rows of a column are thus averaged over the same episodes (Table~\ref{tab:eval_episodes}).

\paragraph{Scenarios and families.}
The 102 fall episodes comprise 80 test episodes from the falling-and-floor-contact family and 22 target-drop episodes from the target-impacts-and-rebounds family in Table~\ref{tab:corpus}.

\begin{table}[h]
  \centering
  \caption{\textbf{Episodes behind the columns of Table~\ref{tab:heldout}.}
  Scenario: held-out episodes of the scenario.
  Reference: episodes in which the quantity can be read from the simulation.
  3D and Video: episodes in which it is also read from the prediction of every model of the block; the column averages these.}
  \label{tab:eval_episodes}
  \footnotesize
  \setlength{\tabcolsep}{4.5pt}
  \begin{tabular}{@{}lrrrr@{}}
    \toprule
    Column & Scenario & Reference & 3D & Video \\
    \midrule
    Trajectory error, rotation, rigidity & 663 & 663 & 663 & \na \\
    Direction & 663 & 606 & 606 & \na \\
    \midrule
    Collision $e$ & 54 & 54 & 48 & 26 \\
    Fall $g$ & 102 & 86 & 85 & 31 \\
    Bounce $e$ & 102 & 86 & 83 & 30 \\
    Friction & 17 & 6 & 6 & 6 \\
    Spring $\omega$ & 20 & 20 & 20 & 20 \\
    Spring amplitude & 20 & 20 & 20 & 20 \\
    \bottomrule
  \end{tabular}
\end{table}

\paragraph{Episodes without a reference.}
The reference is undefined in 16 of the 102 falls and in 11 of the 17 friction slides.
The 16 falls have zero restitution and land without a rebound, so their tracks contain no detected impact that would delimit the first drop.
In the 11 friction slides, which include those with the largest friction, the block comes to rest within two to nine usable frames, fewer than the ten that the block differences need.

\paragraph{Failed read-outs of a prediction.} The models we train give a read-out in most episodes, at least 46 of the 54 collisions and 75 of the 86 falls, in either 2D or 3D branch. The pretrained model, however, largely determines the number of episodes in the video columns: it gives no read-out in 18 of the 54 collisions and in 49 of the 86 falls. A read-out fails for one of four reasons. In a collision, an object shows no steady velocity for at least six frames on one side of the predicted impact (\emph{Window}).
In a fall, the prediction shows no impact within the generated frames, because the object hovers, does not reach the floor, or lands without rebounding, or its first flight is shorter than ten frames (\emph{Rebound}); this is the case in 35 falls of the pretrained model.
In the video, a track can end before the event is complete, for example when two colliding objects merge (\emph{Lost}), and four falls cannot be measured for any model, two with a non-planar simulated trajectory and two that the tracker does not follow in the rendered ground-truth video (\emph{Lift}).

\paragraph{Average ratio.}
For a model $m$ and the first row $r$ of its block, the 3D baseline for the 3D observables and the pretrained model for the video observables, the average ratio is the geometric mean of the error ratios over the six observables $o$,
\begin{equation*}
  \exp\Big(\tfrac{1}{6}\textstyle\sum_{o}\ln\big(\mathrm{MAE}_{o}(m)/\mathrm{MAE}_{o}(r)\big)\Big).
\end{equation*}
\section{Video--3D alignment and attention analysis}
\label{app:align}

\begin{figure*}[t]
  \centering
  \includegraphics[width=\textwidth]{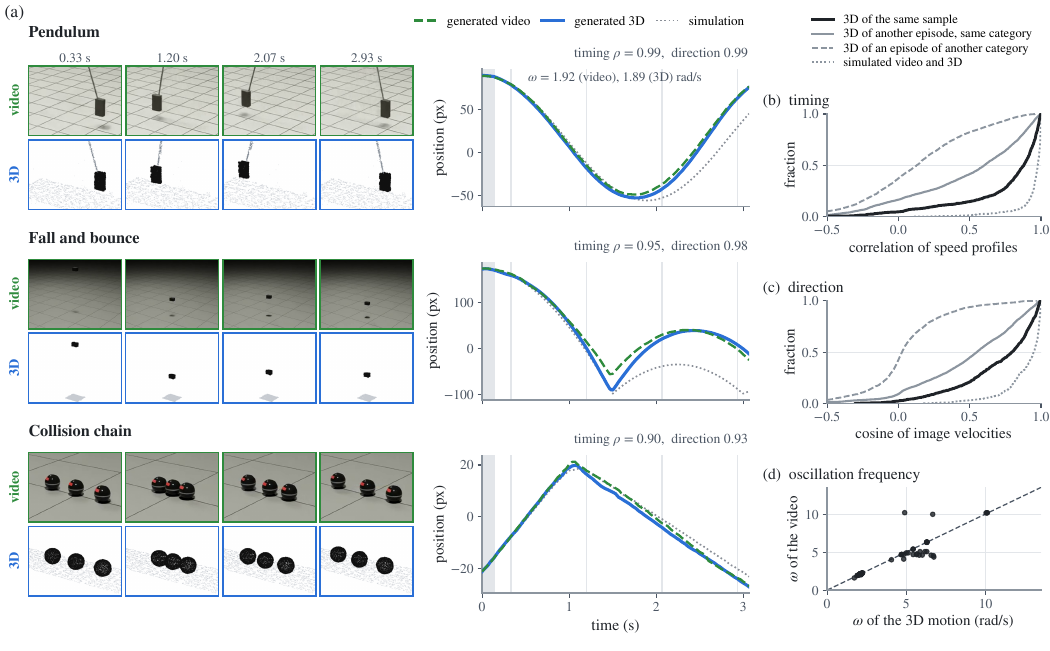}
  \caption{\textbf{Generated video and generated 3D motion on aligned time axes.}
  (a)~Three held-out events sampled by PhySpark.
  Left: generated frames and the generated 3D state seen by the same camera, at four times.
  Right: image position of the object that travels farthest, in the video and in the projected 3D motion; the gray band marks the conditioning frames and the vertical lines the four times.
  The pendulum and the collision chain are at the median timing of their scene category, and the fall is the best aligned of the 25 held-out falls that rebound in both branches.
  (b,\,c)~Cumulative distributions of timing and direction over the moving objects of the 663 held-out episodes.
  (d)~Oscillation frequency of the two branches on the held-out springs and pendula.}
  \label{fig:alignpairs}
\end{figure*}

\begin{figure*}[t]
  \centering
  \includegraphics[width=\textwidth]{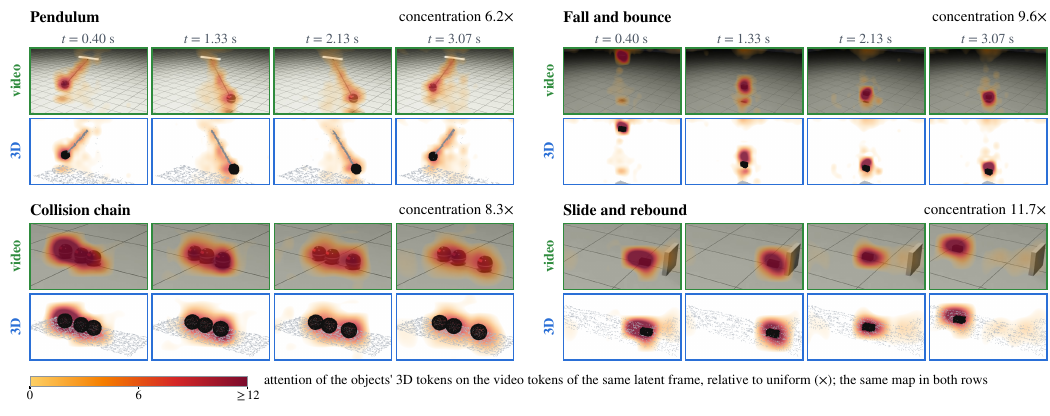}
  \caption{\textbf{The 3D queries attend to their object in the video.}
  Four of the 42 validation episodes probed with PhySpark, each with two rows at the same four times; the median concentration over episodes is 7.7.
  Video: generated frames with the attention of the objects' 3D tokens on the video tokens of the same latent frame, relative to uniform attention.
  3D: the generated 3D state seen by the same camera, objects in black and static points in gray, with the same map behind the points.
  Concentration: median over the tokens of the episode.}
  \label{fig:attention}
\end{figure*}

This section examines, for PhySpark, whether the video branch and the 3D branch generate the same motion, and how attention is distributed across the video frames.

\subsection{Alignment of generated video and 3D motion}
\label{app:alignpairs}

During sampling the 3D queries attend to the video tokens and the video queries do not attend to the 3D tokens, so the question is whether the generated 3D motion describes what the generated video shows.
For the moving objects of the 663 held-out episodes, we compare the track of an object in the generated video with the image track of its generated 3D points, projected with the camera of the episode.
\emph{Timing} is the correlation of the speed profiles of the two tracks, and \emph{direction} is the cosine of their image velocities; the frequency of a spring or pendulum is fitted to each track with a damped cosine.

\paragraph{The 3D motion follows its own video.}
The video agrees with the 3D motion of its own sample far more than with the 3D motion that PhySpark generates for another episode (Table~\ref{tab:align_stats}, Figure~\ref{fig:alignpairs}).
Against another episode of the same scene category, the 3D motion from the same sample scores higher in 89\% of the episodes in timing and in 93\% in direction.
The video is also closer in timing to its own 3D motion than to the simulated 3D motion of the episode (0.88 against 0.64), so the two branches share their deviations from the ground truth.
On the 71 held-out springs and pendula, the frequencies of the two branches differ by 0.03~rad/s in the median and agree within 0.5~rad/s in 80\% of the episodes.

\begin{table}[h]
  \centering
  \caption{\textbf{Agreement of the generated video with 3D motion}: medians over the moving objects of the held-out episodes.
  The last row is a reference.}
  \label{tab:align_stats}
  \footnotesize
  \setlength{\tabcolsep}{4pt}
  \begin{tabular}{@{}lcc@{}}
    \toprule
    Generated video compared with the 3D motion & Timing \up & Direction \up \\
    \midrule
    of the same sample & 0.88 & 0.80 \\
    of another episode, same category & 0.60 & 0.55 \\
    of an episode of another category & 0.13 & 0.03 \\
    \midrule
    Simulated video and simulated 3D state & 0.98 & 0.95 \\
    \bottomrule
  \end{tabular}
\end{table}

\paragraph{The agreement is more on timing than distance.}
The two branches agree on when an object swings, collides, or lands, and less on how far it moves.
Their centroids are 4.9~px apart in the median, and after an impact they can rebound to different heights. Across the 47 tracked held-out falls, the rebound ratios of the two branches (rebound over drop height in the image) differ by 0.25 in the median.

\subsection{Attention correspondence}
\label{app:attention}

The attention of the 3D queries on the video tokens shows which image regions the 3D prediction reads, averaged over the heads, five blocks, and three denoising steps.
A video token covers $32 \times 32$ pixels of one latent frame, so the weights of a 3D query on the video tokens of its own latent frame form a map over the image.
For a 3D token that holds points of a dynamic object, the \emph{concentration} is the share of this map on the video tokens onto which the generated points of the object project, divided by the share of the frame that these tokens cover; a value of 1 means no preference for the object.

\paragraph{The 3D queries attend to their own object.}
The median concentration is 9.0: the video tokens of an object receive about nine times the attention that a uniform map would give them (Figure~\ref{fig:attention}).
The concentration exceeds 1 for 97\% of the tokens, and its median over the tokens of an episode exceeds 1 in 41 of the 42 episodes.

\paragraph{The attention follows the object in time.}
A query places 11\% of its video attention on its own latent frame, against 4\% for uniform attention, and its own frame is the most attended generated frame for every token.
For objects that move by more than one video token within 16 frames, the concentration falls when the position of the object is taken at another time: from 7.8 at the time of the query to 5.2 and 4.0 for the position 0.27~s earlier and later.

\section{Video dynamics controlled by physical parameters}
\label{app:sweeps}

Parameter-conditioned PhySpark receives the physical parameters as input, and the sweeps of Section~\ref{sec:heldout} test whether its predictions respond to changes in a supplied parameter in accordance with the governing physical law.

\paragraph{Sweep.}
We keep the conditioning frames, set one physical parameter of the condition to each of several values, and sample video and 3D motion jointly as in Appendix~\ref{app:eval}.
The value enters through the parameter channels of the 3D conditioning frames and through the physics-parameter AdaLN, which is its only path to the video, because the video queries do not attend to the 3D tokens.

\begin{figure*}[t]
  \centering
  \includegraphics[width=\textwidth]{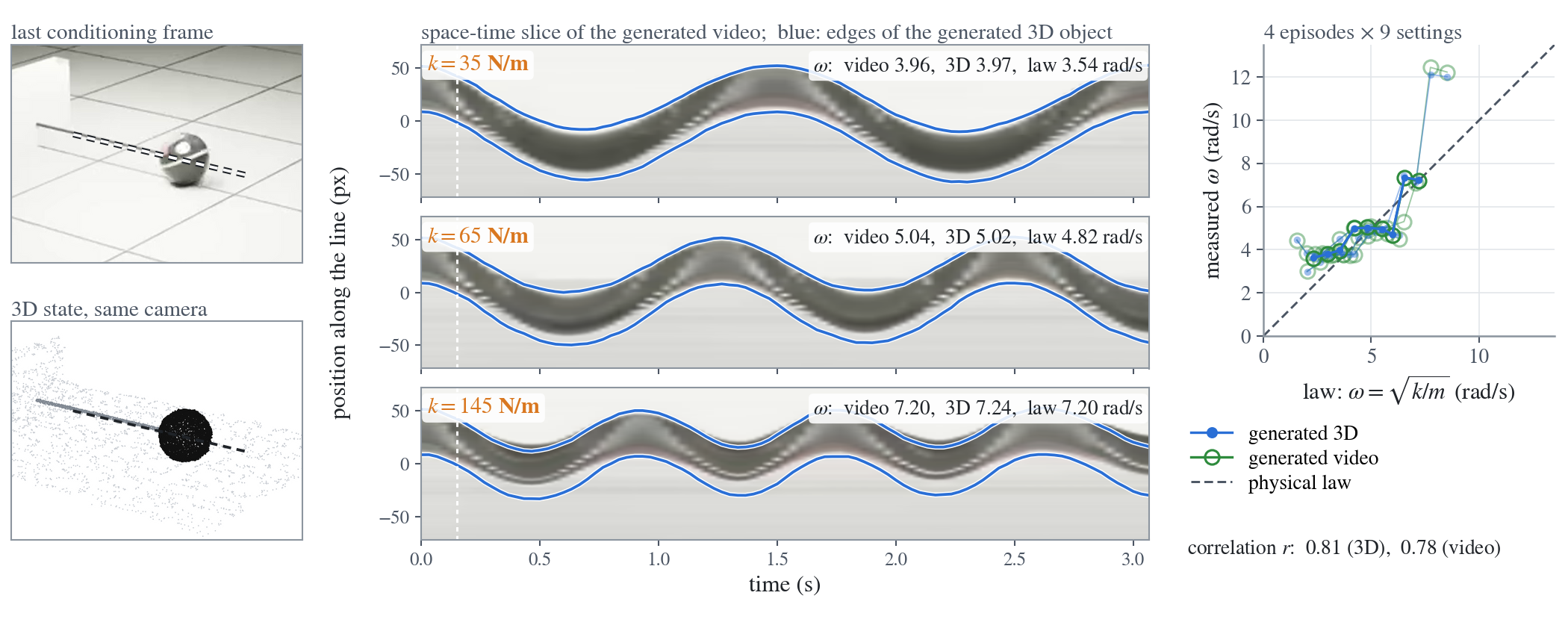}
  \caption{\textbf{Stiffness sweep in both branches.}
  One validation spring episode sampled by parameter-conditioned PhySpark with three values of the stiffness $k$, from the same conditioning frames.
  Left: the last conditioning frame and its 3D state seen by the same camera, with the line along which the video is sliced.
  Middle: space-time slices of the generated videos along that line, with the two edges of the generated 3D object in blue; the object in the video stays between them, and both oscillate faster as $k$ grows.
  Right: frequency of both branches against the law, for the four spring episodes and nine settings; the episode on the left is drawn in full color.}
  \label{fig:sweep_k}
\end{figure*}

\begin{figure*}[t]
  \centering
  \includegraphics[width=\textwidth]{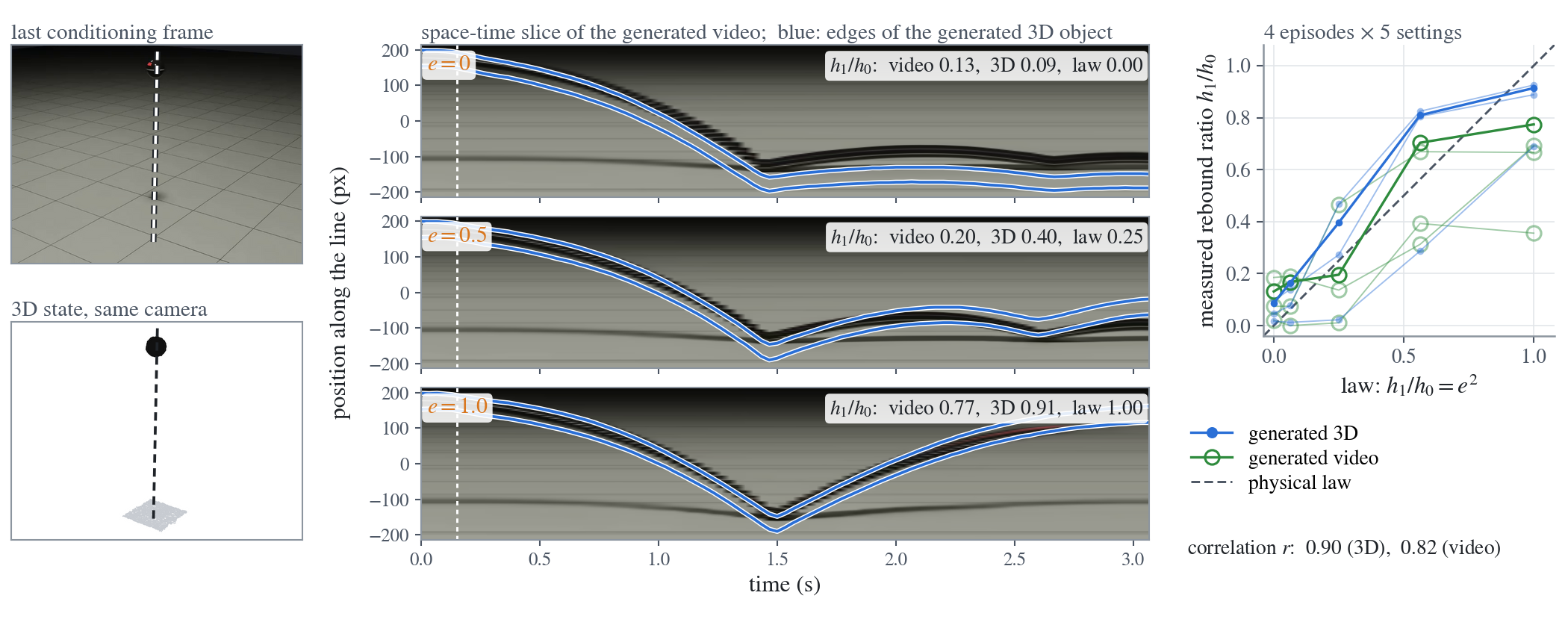}
  \caption{\textbf{Restitution sweep in both branches.}
  A sphere dropped on the floor, sampled by parameter-conditioned PhySpark with three values of the restitution $e$, in the layout of Figure~\ref{fig:sweep_k}.
  Both branches reach the floor at the same time and rebound higher as $e$ grows.
  Right: rebound ratio of both branches against the law, for the four floor-bounce episodes and five settings.}
  \label{fig:sweep_e}
\end{figure*}

\paragraph{Read-outs.}
The observable that a parameter governs is read from the centroid of each object in the generated 3D motion and from the track of the object in the generated video.
A frequency comes from a damped-cosine fit, and the rebound ratio is the height regained after the first impact over the height of the fall. With the stiffness, the frequencies of the 3D motion and of the video rise together and agree within 0.5~rad/s in 35 of the 36 samples, although they rise less steeply than the law (Figure~\ref{fig:sweep_k}). Increasing restitution produces higher rebounds in both branches (Figure~\ref{fig:sweep_e}).

\section{Physics-IQ: protocol, results, and visual comparisons}
\label{app:physiq}

\begin{table*}[t]
  \centering
  \caption{\textbf{Complete Physics-IQ results} across backbones and post-training settings.
  $^\dagger$Pretrained reference without post-training.}
  \label{tab:physiq_full}
  \footnotesize
  \newcommand{\hlc}{\cellcolor{stageorange}}
  \newcommand{\hle}[1]{\multicolumn{1}{>{\columncolor{stageorange}[\tabcolsep][0pt]}c@{}}{#1}}
  \begin{tabular}{@{}llcccccc@{}}
    \toprule
    Backbone & Setting & Overall \up & Solid \up & Fluid \up & Optics \up & Thermo.\ \up & Magnetism \up \\
    \midrule
    \multirow{3}{*}{\makecell[l]{Cosmos-\\Predict2.5}} & Pretrained & 38.34 & 41.39 & 36.72 & 31.48 & 38.30 & 42.04 \\
    & Video-only fine-tuning & 45.98 & 50.16 & 40.07 & 40.07 & 55.39 & 40.06 \\
    & \hlc PhySpark & \hlc 48.08 & \hlc 55.60 & \hlc 35.07 & \hlc 41.56 & \hlc 47.46 & \hle{34.20} \\
    \midrule
    \multirow{3}{*}{LVP} & Pretrained & 42.85 & 50.25 & 31.08 & 34.21 & 50.32 & 22.94 \\
    & Video-only fine-tuning & 47.03 & 56.67 & 38.30 & 34.58 & 41.81 & 19.33 \\
    & \hlc PhySpark & \hlc 46.83 & \hlc 58.69 & \hlc 37.38 & \hlc 28.87 & \hlc 38.67 & \hle{20.08} \\
    \midrule
    \multirow{7}{*}{Cosmos 3 Nano} & Pretrained & 43.31 & 49.31 & 43.15 & 34.33 & 28.16 & 20.35 \\
    & Video-only fine-tuning & 45.71 & 52.77 & 41.69 & 36.27 & 41.01 & 19.98 \\
    & \hlc PhySpark & \hlc 48.60 & \hlc 58.24 & \hlc 41.69 & \hlc 37.33 & \hlc 25.25 & \hle{25.35} \\
    & \hlc \makecell[l]{Parameter-conditioned PhySpark\\(training-derived scale)} & \hlc 51.83 & \hlc 62.75 & \hlc 40.00 & \hlc 36.90 & \hlc 41.18 & \hle{30.01} \\
    & \hlc \makecell[l]{Parameter-conditioned PhySpark\\(WMReward-selected scale)} & \hlc 54.36 & \hlc 67.09 & \hlc 40.00 & \hlc 36.90 & \hlc 41.18 & \hle{30.01} \\
    \midrule
    Cosmos 3 Super (64B) & Pretrained$^\dagger$ & 50.04 & 57.74 & 31.53 & 46.66 & 41.39 & 45.96 \\
    \bottomrule
  \end{tabular}
\end{table*}

\subsection{Protocol}
\label{app:physiq_protocol}

\paragraph{Benchmark and score.}
Physics-IQ~\cite{DBLP:conf/wacv/MotamedCSJG26} contains 66 real scenarios, each filmed from three viewpoints and recorded twice; a model observes the beginning of an event and continues it for 5~s. Four metrics compare the moving pixels of the generated and the real video: where the scene moves (spatial IoU), where and when (spatiotemporal IoU), where and how much (weighted spatial IoU), and the mean squared error. Each metric is calibrated against its value between the two real recordings to account for real variances.

\paragraph{Conditioning and sampling.}
Each model is conditioned on the caption and on the last five frames of the 16~fps conditioning clip, and the 80 frames (5~s) that follow are scored. Sampler settings are fixed across the rows of a backbone: Cosmos-Predict2.5 ($1280 \times 704$) and Cosmos 3 ($832 \times 480$) use 35 steps, guidance 7, and shift 5; LVP ($832 \times 480$) uses 40 steps, guidance 1.5 on the history and 2.5 on the caption, and shift 3, with seed 0. The Cosmos 3 Super reference$^\dagger$ is the original 64B checkpoint without post-training, with the benchmark caption in the model's native prompt format.

\subsection{Parameter conditioning and scale selection}
\label{app:physiq_param}

We evaluate how physical parameter conditioning and the choice of length unit $S$ affect prediction on Physics-IQ.

\paragraph{Parameters.}
GPT-6 Astra~\cite{openai2026gpt6astra} estimates the physical parameters from the conditioning frames and captions, using prompts with explicit constraints. We keep these estimates fixed in physical units across the two length-scale settings below.

\paragraph{Training-derived length unit.}
The default, training-derived scale is the mean length unit of the training episodes of the similar scene category, which exists for 29 of the 38 Solid Mechanics scenarios, and of all training episodes for the other nine.

\paragraph{WMReward-guided scale selection.}
Alternatively, we generate five candidate continuations with different values of the length unit $S$ for Solid Mechanics scenarios only and select the candidate ranked best by WMReward~\cite{DBLP:conf/cvpr/YuanZFBHHHBDR26}. All scale-dependent normalized quantities are recomputed consistently for each candidate, and other physical parameters are fixed across the candidates. The selected outputs are frozen before scoring. Neither the parameter estimation nor the scale selection uses Physics-IQ scores.

\subsection{Complete results}
\label{app:physiq_results}

\paragraph{The overall score rises with Solid Mechanics on two of the three backbones.}
Solid Mechanics covers 38 of the 66 scenarios (Table~\ref{tab:physiq_full}).
Co-training raises the overall score from 45.98 to 48.08 on Cosmos-Predict2.5 and from 45.71 to 48.60 on Cosmos 3 Nano.
On LVP it remains comparable (47.03 to 46.83) although Solid Mechanics gains 2.02 points, because the Optics and Thermodynamics scores fall.
On Cosmos 3 Nano, parameter-conditioned PhySpark reaches 51.83 with the training-derived scale, and scale selection raises it to 54.36.

\paragraph{Gains in spatiotemporal agreement.}
About 60\% of the gain of PhySpark over video-only fine-tuning comes from the spatiotemporal IoU (3.22 of 5.44 points on Cosmos-Predict2.5 and 3.32 of 5.47 on Cosmos 3 Nano), whereas video-only fine-tuning gains most over the pretrained model in the spatial IoU. Parameter conditioning adds 4.65 points over PhySpark in the same term, and scale selection adds 2.41 of its 4.34-point gain there.

\subsection{Visual comparisons}
\label{app:physiq_visual}

\renewcommand{\dblfloatpagefraction}{0.85}
\begin{figure*}[p]
  \centering
  \includegraphics[width=\textwidth]{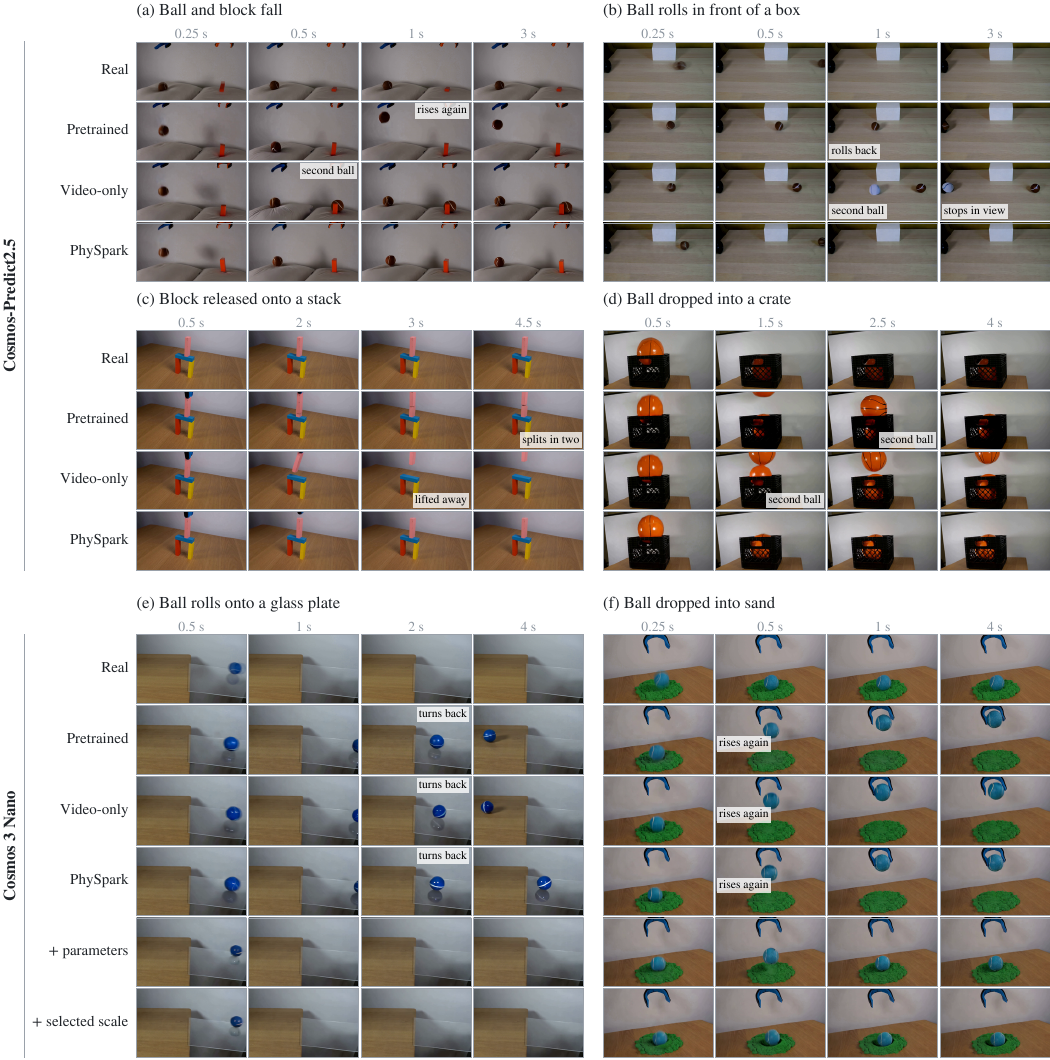}
  \caption{\textbf{Visual comparisons on Physics-IQ Solid Mechanics.}
  All rows of a scenario continue the same five conditioning frames; times are counted from the last of them.
  \emph{Cosmos-Predict2.5} (top): the pretrained model reverses the motion, so that the landed ball rises again (a) and the rolling ball turns back (b); video-only fine-tuning removes the reversal but adds a second ball (a, b) and stops the rolling ball in view (b); with PhySpark the objects land and stay (a) and the ball rolls out of view (b), as in the real videos.
  When an object is released (c, d), the pretrained model breaks the block in two and adds a second ball, and video-only fine-tuning lifts the block away and leaves a second ball floating; with PhySpark the block stays on the stack and the ball settles in the crate.
  \emph{Cosmos 3 Nano} (bottom): without physical parameters, all three models turn the ball back on the glass plate (e) and lift it out of the sand (f); parameter-conditioned PhySpark, with the training-derived scale (+ parameters) and with the WMReward-selected scale (+ selected scale), lets it roll off the plate and keeps it in the sand.}
  \label{fig:physiq_visual}
\end{figure*}

\paragraph{Co-training corrects the motion without inventing objects.}
On Cosmos-Predict2.5 (Figure~\ref{fig:physiq_visual}), the pretrained model reverses the motion: in (a) the ball lands on the cushion and rises again, at 1~s and at 3~s, and in (b) the ball slows down, rolls back, and leaves the view on the left. Video-only fine-tuning removes both reversals, but a second ball appears in both scenarios, and the ball of (b) stops before the edge of the view and stays there. With PhySpark, the ball rolls off in (b), and the objects land and stay at rest in (a). The score of scenario (b) rises from 27.0 for the pretrained model and 51.5 for video-only fine-tuning to 85.7 for PhySpark. In (c) and (d), a released object should come to rest. The pretrained model breaks the block in two and lets a second ball fly out of the crate; video-only fine-tuning lifts the block off the stack and leaves a second ball floating above the crate; with PhySpark, the block stays on the stack and the ball settles in the crate after one bounce.


\paragraph{Parameter conditioning changes how objects behave at a contact.}
In (e) and (f), on Cosmos 3 Nano, the outcome is decided by a contact that lies after the conditioning frames: with the glass plate, on which the real ball keeps rolling, and with the sand, in which the real ball stays where it lands. On the plate (e), the ball turns back to the table for the pretrained and video-only fine-tuned models and comes to rest on the plate with PhySpark. In the sand (f), the ball rises again and returns to the gripper. With parameters, the ball rolls off the plate within a second, and the dropped ball stays in the sand, after a small rebound with the training-derived scale and without one with the selected scale, which also helps with the speed of the motion.

\section{Robot transfer: protocol and complete results}
\label{app:robot}

We first evaluate stack-stability prediction, then examine transfer to RoboTwin policies, and finally test action learning with the video backbone frozen (Appendix~\ref{app:robot_frozen}).

\subsection{Stack fall video prediction}
\label{app:robot_fall}

\paragraph{Scenes.}
Two sets of two-cube and three-cube stacks are simulated with PhysX and rendered in the style of the PhySpark dataset. The cubes are identical (side 0.6~m, mass 1~kg, friction 0.6, restitution 0.05), and the scenes differ only in the horizontal offsets between the cubes.
The offsets decide the outcome: the top cube falls when its center of mass lies beyond the edge of the cube below, and the two upper cubes of a three-cube stack overturn together when their common center of mass lies beyond the edge of the bottom cube. The test is out of distribution for PhySpark because every training stack is stable.

\paragraph{Test scenes and generation.}
For two cubes, the test has 100 scenes in the ratio of 72 to 28 collapsing to stable stacks, and it includes 32 collapses that are not yet visible, in which the top cube leans by less than $10^\circ$ in the last conditioning frame. For three cubes, the test includes 42 collapsing and 28 stable. The top cube falls alone in 28 collapses, where it already leans by 14--$23^\circ$, and the upper pair overturns in the other 14, which are not yet visible, with a lean of only 2--$3^\circ$. Each model continues the first five frames of a scene at 16~fps, with a caption that describes the stack but not its outcome, and generates 93 frames at $832 \times 480$ with 35 UniPC steps, guidance 7, and shift 5.

\paragraph{Read-out.}
The outcome of a video is first read automatically from tracks and thresholds, and the calls are then verified by the authors. SAM~2.1~\cite{ravi2024sam2} tracks every cube from its ground-truth mask in the first frame. The \emph{separation} of two cubes is the vertical distance between their mask centers in units of the height of a cube mask, taken at the end of the video: it is 1 for a cube that rests on another, 2 between the top and the bottom of a standing three-cube stack, and near 0 for cubes side by side on the floor. A cube has fallen when its separation from the bottom cube is more than 0.5 below its value in the standing stack.
A video in which a cube is lost, two cubes merge, or the camera moves has no valid read-out and counts as wrong. The thresholds were fixed on the ground-truth videos, on which the read-out recovers every simulated outcome, before any generated video was scored. A video is correct when it ends in the simulated outcome; for three cubes this includes which cubes have fallen, the top cube alone or the upper pair.

\begin{table}[h]
  \centering
  \caption{\textbf{Stack fall prediction by simulated outcome.}
  Counts of correct outcomes at the end of the generated video.
  A collapse is visible when the top cube leans by at least $10^\circ$ in the last conditioning frame.
  The totals are those of Table~\ref{tab:robotwin}.}
  \label{tab:fall_full}
  \footnotesize
  \setlength{\tabcolsep}{5pt}
  \begin{tabular}{@{}lrcc@{}}
    \toprule
    Simulated outcome & Scenes & Pretrained & PhySpark \\
    \midrule
    \multicolumn{4}{@{}l}{\emph{Two cubes}} \\
    Stable & 28 & 0 & 28 \\
    Collapse, visible & 40 & 34 & 39 \\
    Collapse, not yet visible & 32 & 16 & 30 \\
    All & 100 & 50 & 97 \\
    \midrule
    \multicolumn{4}{@{}l}{\emph{Three cubes}} \\
    Stable & 28 & 0 & 28 \\
    Top cube falls & 28 & 27 & 28 \\
    Upper pair overturns & 14 & 0 & 8 \\
    All & 70 & 27 & 64 \\
    \bottomrule
  \end{tabular}
\end{table}

\begin{table*}[!t]
  \centering
  \caption{\textbf{RoboTwin 2.0 results at every checkpoint up to update 7,500.}
  Success (\%) on the same 100 fixed scenes per task, written as PhySpark\,/\,pretrained, for the seven tasks of Table~\ref{tab:robotwin}. The checkpoint at update 7,500 is reported in Table~\ref{tab:robotwin}.}
  \label{tab:robotwin_full}
  \footnotesize
  \setlength{\tabcolsep}{4.5pt}
  \begin{tabular}{@{}rcccccccc@{}}
    \toprule
    Update & \makecell{Stack\\Blocks Two} & \makecell{Stack\\Blocks Three} & \makecell{Stack\\Bowls Two} & \makecell{Stack\\Bowls Three} & \makecell{Dump Bin\\Bigbin} & \makecell{Place Object\\Basket} & \makecell{Place\\Empty Cup} & Mean \\
    \midrule
    500 & 0\,/\,0 & 0\,/\,0 & 17\,/\,52 & 0\,/\,4 & 32\,/\,52 & 5\,/\,6 & 17\,/\,9 & 10.1\,/\,17.6 \\
    1{,}000 & 15\,/\,23 & 0\,/\,0 & 74\,/\,79 & 24\,/\,30 & 47\,/\,60 & 32\,/\,57 & 74\,/\,67 & 38.0\,/\,45.1 \\
    1{,}500 & 19\,/\,46 & 0\,/\,7 & 89\,/\,91 & 35\,/\,37 & 80\,/\,77 & 38\,/\,63 & 84\,/\,85 & 49.3\,/\,58.0 \\
    2{,}000 & 54\,/\,20 & 14\,/\,6 & 80\,/\,84 & 52\,/\,67 & 80\,/\,78 & 52\,/\,52 & 84\,/\,80 & 59.4\,/\,55.3 \\
    2{,}500 & 61\,/\,15 & 13\,/\,29 & 86\,/\,85 & 63\,/\,51 & 85\,/\,88 & 61\,/\,68 & 85\,/\,48 & 64.9\,/\,54.9 \\
    3{,}000 & 61\,/\,51 & 23\,/\,37 & 93\,/\,88 & 62\,/\,64 & 90\,/\,61 & 58\,/\,59 & 93\,/\,70 & 68.6\,/\,61.4 \\
    3{,}500 & 75\,/\,29 & 13\,/\,20 & 84\,/\,88 & 58\,/\,64 & 91\,/\,72 & 59\,/\,54 & 92\,/\,75 & 67.4\,/\,57.4 \\
    4{,}000 & 91\,/\,58 & 60\,/\,45 & 92\,/\,90 & 72\,/\,72 & 95\,/\,86 & 71\,/\,71 & 94\,/\,82 & 82.1\,/\,72.0 \\
    4{,}500 & 83\,/\,73 & 40\,/\,54 & 94\,/\,88 & 78\,/\,59 & 93\,/\,90 & 68\,/\,56 & 91\,/\,70 & 78.1\,/\,70.0 \\
    5{,}000 & 89\,/\,81 & 49\,/\,60 & 96\,/\,90 & 79\,/\,72 & 93\,/\,90 & 66\,/\,72 & 94\,/\,73 & 80.9\,/\,76.9 \\
    5{,}500 & 92\,/\,66 & 65\,/\,55 & 88\,/\,94 & 81\,/\,74 & 92\,/\,83 & 74\,/\,71 & 98\,/\,75 & 84.3\,/\,74.0 \\
    6{,}000 & 96\,/\,87 & 65\,/\,59 & 95\,/\,89 & 79\,/\,81 & 95\,/\,92 & 73\,/\,70 & 93\,/\,86 & 85.1\,/\,80.6 \\
    6{,}500 & 95\,/\,91 & 84\,/\,71 & 94\,/\,94 & 80\,/\,75 & 94\,/\,91 & 75\,/\,64 & 95\,/\,69 & 88.1\,/\,79.3 \\
    7{,}000 & 94\,/\,88 & 88\,/\,78 & 92\,/\,94 & 77\,/\,74 & 96\,/\,91 & 78\,/\,71 & 95\,/\,81 & 88.6\,/\,82.4 \\
    \textbf{7{,}500} & 98\,/\,86 & 87\,/\,78 & 95\,/\,87 & 85\,/\,73 & 93\,/\,89 & 75\,/\,74 & 96\,/\,84 & 89.9\,/\,81.6 \\
    \bottomrule
  \end{tabular}
\end{table*}

\paragraph{The pretrained model loses every stable stack.}
Table~\ref{tab:fall_full} splits the scenes of Table~\ref{tab:robotwin} by simulated outcome.
The pretrained model loses all 56 stable stacks, whose cubes grow and merge during the video, whereas PhySpark keeps every one of them at rest (Figure~\ref{fig:robot}, top).

\paragraph{PhySpark predicts collapses that are not yet visible.}
Of the 32 two-cube collapses whose top cube leans by less than $10^\circ$ in the last conditioning frame, PhySpark predicts 30 and the pretrained model 16.
Of the 14 three-cube scenes in which the upper pair overturns, with a lean of 2--$3^\circ$, PhySpark predicts 8 and the pretrained model none.
In the example of Figure~\ref{fig:robot} (bottom), which leans by $2^\circ$, the pretrained model drops only the top cube and leaves the middle cube balanced on an edge, whereas PhySpark overturns the two upper cubes together, as in the simulation.

\subsection{Joint video--action policies}
\label{app:robot_policies}

\paragraph{Policies.}
Both policies use the joint video--action formulation of Section~\ref{sec:robot}: Cosmos 3 Nano denoises a short video plan together with the actions that realize it, and neither policy receives physical parameters.
The pretrained policy follows the Cosmos 3 official recipe for model fine-tuning. The PhySpark policy starts from the post-trained video model without its 3D branch and keeps the video-model weights fixed with new rank-32 adapter to learn the task.

\paragraph{Training and evaluation.}
We train per-task policies from the 50 demonstrations that RoboTwin~\cite{DBLP:journals/corr/abs-2506-18088} provides in its clean setting on the Aloha-AgileX dual-arm robot, with the same schedule and seed for both policies.
A policy observes a $384 \times 320$ mosaic of the head camera above the two wrist cameras at 15~fps, the 14 joint positions, and the instruction.
From one observed frame (10\% of the training windows) or five (90\%), it predicts 32 frames and 32 commands, which are absolute joint positions standardized with the statistics of the task.
After a linear warm-up, the learning rate follows cosine decay from a peak of $5 \times 10^{-5}$ for the generation transformer, $10^{-4}$ for the adapter, and $2.5 \times 10^{-4}$ for the newly initialized action layers, which start from the same weights in both policies.
Both policies are evaluated in closed loop on the same 100 fixed scenes per task after 7,500 updates of 64 samples when model converges.
A plan is sampled with 30 UniPC steps and no guidance, from one frame at the start and from the latest five afterwards; the policy executes 24 of its 32 commands and replans, until success or the step limit of the task.

\paragraph{PhySpark leads at every checkpoint from update 2,000 on.}
Table~\ref{tab:robotwin_full} lists the 15 checkpoints up to update 7,500, the one of Table~\ref{tab:robotwin}.
The pretrained policy has the higher mean success during the first 1,500 updates; at each of the 12 later checkpoints PhySpark leads, by 4.0 to 10.3 points (8.3 at update 7,500: 89.9\% against 81.6\%).

\paragraph{PhySpark fails less often where contact decides the outcome.}
We inspect the head-camera video of failed trials of both policies on one stacking task, Stack Blocks Three, and one other task, Place Empty Cup, and classify it by its first error (Table~\ref{tab:robot_failures}). On Stack Blocks Three, the difference lies at the first stacking step: the stack of two is lost before the third block arrives in 12 trials of the pretrained policy and in 5 of PhySpark, whereas the tower fails at the third placement in 6 and 5. On Place Empty Cup, 11 of the 16 failures of the pretrained policy are failed grasps, in 7 of which the arm carries out the transport and the release without the cup; PhySpark fails 4 times, each time by leaving behind a cup that starts at the border of the head-camera view or outside it. Figures~\ref{fig:teaser} and~\ref{fig:robot_qual} show that the pretrained policy releases a block where the block below does not support it, or releases an empty gripper over the coaster, and does not recover. Releasing a block where it is supported is the configuration that the stack fall prediction asks the video model to judge.

\newpage
\begin{nolinenumbers}
\noindent\begin{minipage}{\columnwidth}
  \centering
  \captionof{table}{\textbf{First error of every failed trial} at update 7,500 on the 100 scenes of each task, by inspection of the head-camera videos.}
  \label{tab:robot_failures}
  \footnotesize
  \begin{tabular}{@{}lcc@{}}
    \toprule
    First error & Pretrained & PhySpark \\
    \midrule
    \multicolumn{3}{@{}l}{\emph{Stack Blocks Three}} \\
    Stack of two lost before the third block arrives & 12 & 5 \\
    Tower fails at the third placement & 6 & 5 \\
    Wrong stacking order & 2 & 1 \\
    Block lost in transport & 2 & 2 \\
    All failures & 22 & 13 \\
    \midrule
    \multicolumn{3}{@{}l}{\emph{Place Empty Cup}} \\
    Arm reaches the coaster without the cup & 7 & 4 \\
    Cup tipped over during the grasp & 2 & 0 \\
    Cup never lifted & 2 & 0 \\
    Cup carried but not left on the coaster & 5 & 0 \\
    All failures & 16 & 4 \\
    \bottomrule
  \end{tabular}
\end{minipage}
\end{nolinenumbers}
\par\medskip

\twocolumn[{%
\begin{minipage}{\textwidth}
\subsection{Action learning with a frozen video backbone}
\label{app:robot_frozen}
\begin{minipage}{\textwidth}
  \centering
  \includegraphics[width=\textwidth]{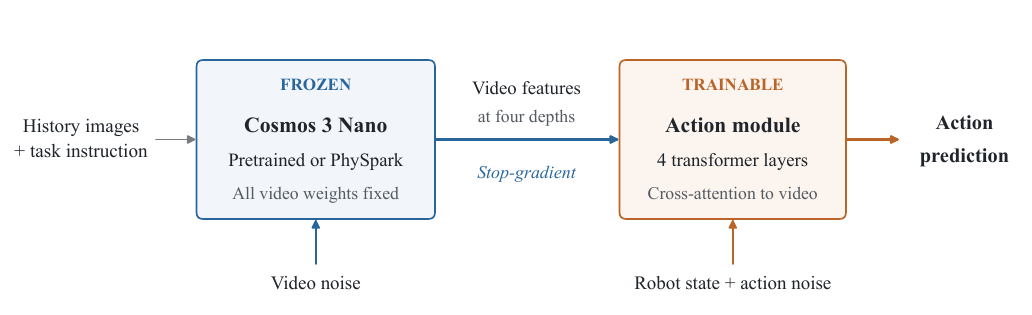}
  \captionof{figure}{\textbf{Action learning from a frozen video backbone.}
  Observed images and the task instruction condition either pretrained Cosmos~3 Nano or PhySpark.
  A separate, trainable action module accesses video features from four backbone depths through cross-attention, with gradients stopped at the video features.
  Robot states and action tokens enter only the action module.
  All video-model weights, including PhySpark's post-training adapters, remain frozen.
  The two action modules have identical architectures and initial weights.}
  \label{fig:robot_frozen_arch}
\end{minipage}
\end{minipage}
\vspace{1em}
}]

The policies in Section~\ref{sec:robot} jointly predict video and actions through a shared Cosmos~3 Nano backbone, adapting its representations through fine-tuning as detailed in Appendix~\ref{app:robot_policies}. To examine the contribution of PhySpark's video representations more directly, we freeze the video model and train a separate action module conditioned on its features (Figure~\ref{fig:robot_frozen_arch}).
This experiment tests whether the representations learned through physical post-training benefit action learning without further adaptation of the video backbone to robot demonstrations.


\begin{figure*}[t]
  \centering
  \includegraphics[width=\textwidth]{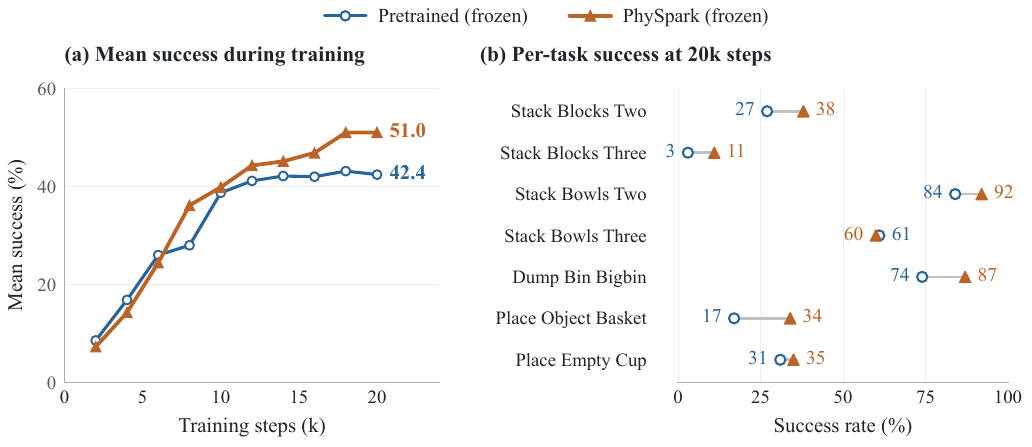}
  \caption{\textbf{Robot transfer with frozen video representations.}
  (a) Mean closed-loop success over the seven tasks of Table~\ref{tab:robotwin_full} at each evaluation checkpoint.
  (b) Per-task success at the fixed final checkpoint of 20,000 updates.
  Both models are evaluated on the same 100 scenes per task.
  PhySpark improves the final seven-task mean from 42.4\% to 51.0\%, with higher success on six tasks and a one-point decrease on Stack Bowls Three.}
  \label{fig:robot_frozen_results}
\end{figure*}

\paragraph{Controlled comparison.}
We compare the pretrained and PhySpark video backbones while holding the action architecture, initial weights, training data, schedule, and random seed fixed.
The action module has four transformer layers and approximately 0.958B trainable parameters.
The four transformer blocks in both modules are initialized from layers 9, 18, 27, and 36 of the same original Nano checkpoint; the new input/output layers and gates also use identical initial weights.
They denoise action tokens using robot states and video features through self-attention and cross-attention.
Only the action module is updated; the video backbone, including the PhySpark adapters, is frozen throughout training.
The action architecture, task-training setup, and optimization differ from Appendix~\ref{app:robot_policies}, so absolute success rates are not directly comparable across the two experiments.

\paragraph{Data and task sampling.}
Each of the seven tasks provides 50 demonstrations. We use the same observation layout and action representation as Appendix~\ref{app:robot_policies}: a $384\times320$ (height $\times$ width) three-camera mosaic at 15~fps and 14-dimensional absolute joint positions.
Actions and robot states use separate, shared z-score statistics computed from an equally weighted mixture of the seven tasks. For each dimension, task means $\mu_k$ and standard deviations $\sigma_k$ are combined as
\begin{equation*}
  \mu=\frac{1}{7}\sum_{k=1}^{7}\mu_k,\qquad
  \sigma^2=\frac{1}{7}\sum_{k=1}^{7}(\sigma_k^2+\mu_k^2)-\mu^2.
\end{equation*}
Both backbones use the same statistics; these differ from the task-specific statistics in Appendix~\ref{app:robot_policies}.
Training cycles deterministically across tasks with equal frequency over the sampling stream. Within each task, valid demonstration windows are shuffled and traversed before reshuffling, so longer demonstrations contribute more windows.
Both models share window order, action noise, and flow times.

\paragraph{Video features.}
The frozen video model predicts 32 future frames from observed images and the task instruction using 30 UniPC steps, shift 5, and guidance 1.
We retain all valid video tokens from layers 9, 18, 27, and 36 at the final denoising forward pass, before the final UniPC latent update.
These features include the observed history and predicted future, without spatial pooling; they are not obtained by re-encoding the final generated video.
The four action blocks attend to the corresponding feature depths. Video sampling finishes before action sampling, and the video features remain fixed throughout the 20 Euler steps used to generate actions.

\paragraph{Feature caching.}
During training, video features are computed offline from observed images and instructions. Ground-truth future images, robot states, and action labels do not enter the video model; ground-truth actions supervise only the action module.
Each window has two fixed observation/instruction variants, alternated across task epochs and shared between the two models. Both variants use the three-camera mosaic, with one or five history frames in approximately 10\% or 90\% of cases, respectively.

\paragraph{Training and evaluation.}
We train one action module per video backbone jointly on the seven RoboTwin tasks of Table~\ref{tab:robotwin_full}, using action flow matching for 20,000 updates with batch size 64 and seed 42.
AdamW uses a 200-update warm-up followed by cosine learning-rate decay; peak rates are $5\times10^{-5}$ for initialized transformer blocks and $10^{-4}$ for new input/output layers and gates, decaying to $10^{-5}$.
Evaluation uses the same 100 fixed scenes per task for both models and the official task-success criteria.
Each plan observes one frame initially and five subsequently, predicts 32 actions, and executes the first 24 before replanning.
We evaluate every 2,000 updates and report the fixed final checkpoint at 20,000 updates in Table~\ref{tab:robot_frozen}; each model uses one training seed.

\par\medskip
\begin{nolinenumbers}
\noindent\begin{minipage}{\columnwidth}
  \centering
  \captionof{table}{\textbf{RoboTwin success with a frozen video backbone.}
  Closed-loop success (\%) on the seven tasks of Table~\ref{tab:robotwin_full} after 20,000 action-training updates, on 100 fixed scenes per task.
  Column names identify the frozen video backbone; only the separate action module is trained.
  $\Delta$ is in percentage points.}
  \label{tab:robot_frozen}
  \small
  \setlength{\tabcolsep}{4pt}
  \begin{tabular}{@{}lrrr@{}}
    \toprule
    Task & Pretrained & PhySpark & $\Delta$ \\
    \midrule
    Stack Blocks Two & 27 & \textbf{38} & $+11$ \\
    Stack Blocks Three & 3 & \textbf{11} & $+8$ \\
    Stack Bowls Two & 84 & \textbf{92} & $+8$ \\
    Stack Bowls Three & \textbf{61} & 60 & $-1$ \\
    Dump Bin Bigbin & 74 & \textbf{87} & $+13$ \\
    Place Object Basket & 17 & \textbf{34} & $+17$ \\
    Place Empty Cup & 31 & \textbf{35} & $+4$ \\
    \midrule
    Mean (seven tasks) & 42.4 & \textbf{51.0} & $+8.6$ \\
    \bottomrule
  \end{tabular}
\end{minipage}
\end{nolinenumbers}
\par\medskip

\paragraph{Results.}
At the final checkpoint of 20,000 updates, PhySpark increases mean success over the seven tasks from 42.4\% to 51.0\%, a gain of 8.6 percentage points (Table~\ref{tab:robot_frozen}).
The largest gains are on Place Object Basket ($+17$ points), Dump Bin Bigbin ($+13$), and Stack Blocks Two ($+11$).
Success improves on six of seven tasks; Stack Bowls Three changes from 61\% to 60\%.
The mean is higher at every evaluated checkpoint from 8,000 updates onward (Figure~\ref{fig:robot_frozen_results}), so the improvement is not limited to the final checkpoint.
Because the action modules start from identical weights and the video backbones remain fixed, these results support the transfer of PhySpark's learned video representations to robot policies without joint adaptation of the video model.

\end{document}